%% file: main.tex
\documentclass[10pt,twocolumn,letterpaper]{article}
\usepackage[pagenumbers]{cvpr}
\input{preamble}
\definecolor{cvprblue}{rgb}{0.21,0.49,0.74}
\usepackage[breaklinks,colorlinks,allcolors=cvprblue]{hyperref}
\usepackage{booktabs}
\usepackage{graphicx}

\title{3DIS: Real-Time Hybrid Relighting via 3D Importance Sampling from 3DGS Scenes}

\author{%
  Jingjiao You$^{1}$\quad Yuanyang Zhang$^{1}$\quad Yilong Liu$^{1}$\quad Li Yao$^{1,*}$\quad Cunjian Chen$^{2,*}$\quad Tien-Tsin Wong$^{2,*}$\\[4pt]
  {\normalsize $^{1}$School of Computer Science and Engineering, Southeast University, Nanjing, China}\\
  {\normalsize $^{2}$Department of Data Science \& AI, Monash University, Melbourne, Australia}
}

\begin{document}
\maketitle
\begingroup
\renewcommand{\thefootnote}{\fnsymbol{footnote}}
\footnotetext[1]{Corresponding authors.}
\endgroup
\input{sec/0_abstract}    
\input{sec/1_intro}
\input{sec/2_formatting}

\input{sec/3_finalcopy}
\input{sec/4_Experiments}

\input{sec/5_Conclusion}
{
    \small
    \bibliographystyle{ieeenat_fullname}
    \bibliography{main}
}

\input{sec/X_suppl}
\end{document}

%% file: preamble.tex
\makeatletter
\apptocmd{\@maketitle}{%
  \begin{center}
    \begin{minipage}{\textwidth}
      \centering
      \includegraphics[width=\linewidth]{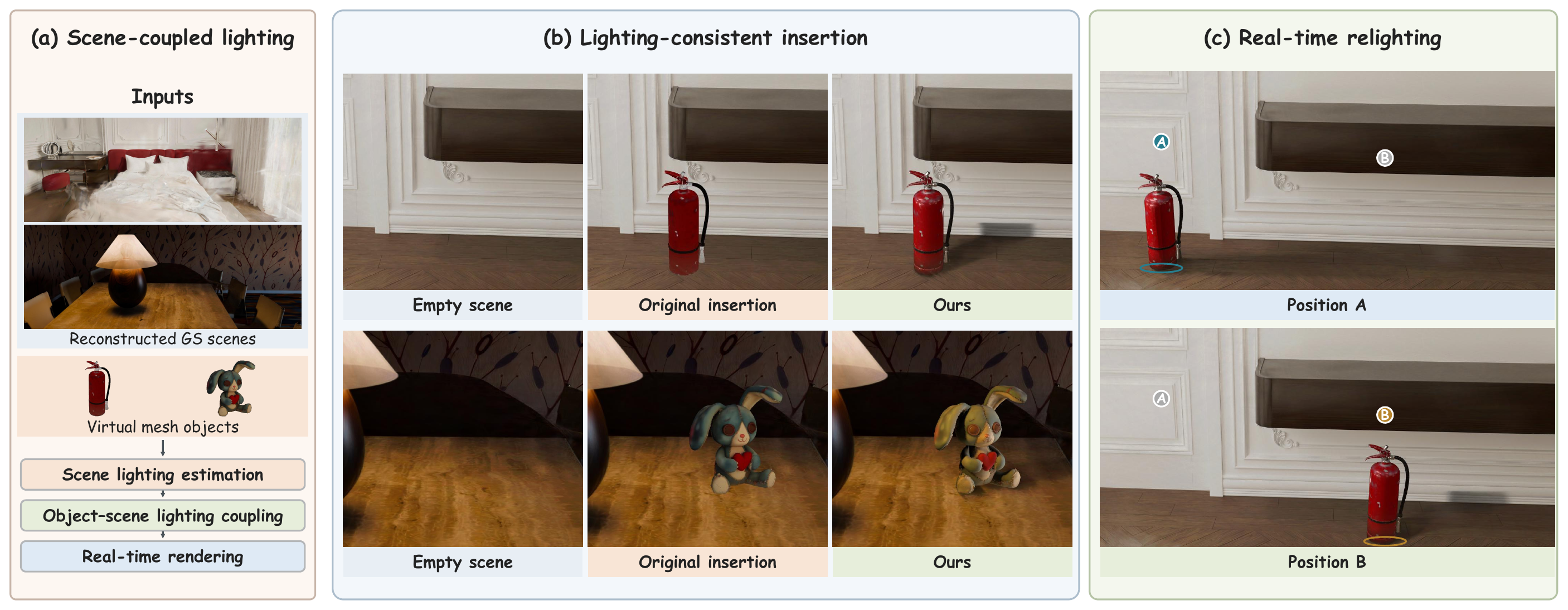}
      \captionof{figure}{%
        \textbf{Scene-consistent object insertion and real-time relighting in Gaussian Splatting scenes.} (a) Given a reconstructed GS scene and a virtual mesh object, our method estimates scene illumination and couples the object’s appearance to the surrounding environment. (b) Compared with original insertion, our method produces scene-consistent object shading and cast shadows, improving visual integration. (c) As the object moves within the scene, its shading and shadows adapt to its position in real time.
      }
      \label{fig:teaser}
    \end{minipage}
  \end{center}
  \vspace{0.5em}
}{}{\PackageError{teaser}{Failed to patch title block}{}}
\makeatother

%% file: sec/0_abstract.tex
\begin{abstract}

Gaussian Splatting enables realistic scene reconstruction and efficient rendering, but its appearance-based representation makes object-level interaction difficult. Inserting mesh objects offers a practical way to enrich these scenes with editable and interactive content. However, achieving consistent lighting remains challenging because Gaussian appearance does not explicitly describe the scene illumination. A single environment map cannot fully capture spatial lighting changes, while independently estimated HDR maps may have inconsistent brightness and colors. We propose a method that reconstructs a shared spatial lighting field from multiple HDR probes using virtual point lights (VPL). Semantic light-source constraints guide direct lighting, while additional point lights approximate indirect illumination. We first optimize light energy, then refine light colors while encouraging spatial consistency. The resulting lighting field supports mesh placement and movement, with material-aware shading and shadow map based visibility used to render the appearance and shadows. Experiments on the ComGS benchmark and a custom Blender-rendered mesh-insertion benchmark demonstrate that our method achieves lighting-consistent object insertion and supports real-time relighting during interactive object movement.
Project repository: \url{https://github.com/YouJ-SEU/3DIS}.
\end{abstract}

%% file: sec/1_intro.tex
\section{Introduction}
\label{sec:intro}

Recent advances in neural scene representations have enabled high-quality reconstruction and real-time rendering of complex environments. In particular, 3D Gaussian Splatting (3DGS)~\citep{kerbl20233d} represents a scene using explicit anisotropic Gaussian primitives and supports efficient rasterization with high visual fidelity. These capabilities make it well suited to immersive applications such as virtual reality~\citep{tu2025vrsplat}, augmented reality~\citep{zhai2025splatloc}, and interactive visualization~\citep{sinha2024spectralsplatsviewer}. However, the appearance encoded by 3DGS is primarily optimized for reproducing the captured scene from the observed viewpoints. It does not explicitly provide a reusable representation of the scene illumination, which makes the integration of separately created virtual objects (e.g. triangular mesh) difficult.

Inserting a textured 3D mesh into a reconstructed 3DGS scene requires more than geometric alignment and alpha compositing. The inserted object should be illuminated with a lighting condition that is consistent with the surrounding scene. This may include both the direct (e.g. the contribution from dominant light sources) and indirect illumination (reflection from the nearby environment). Without such illumination coupling, the inserted object may appear visually inconsistent with the reconstructed environment. Such inconsistency is especially apparent  when the object is moving, or as viewed from different directions. Existing image-based and video-based illumination estimation methods can recover HDR environment maps for specific viewpoints, but their predictions are generally tied to a particular query location or camera trajectory. They therefore do not directly provide a persistent spatial lighting representation for interactive object manipulation.

We propose to address this problem by estimating a reusable set of 3D point light sources that approximates the illumination of the given 3DGS scene. This set of point lights only cast light to the inserted objects, and does not affect the 3DGS during the final rendering.  Our key observation is that the Gaussian scene can be queried at multiple spatial locations to obtain local RGB-D observations of the surrounding environment. Such observations provide the supervision for reconstructing a set of point light sources, each with different position, intensity, and color. Collectively, these point lights ressemble the complex illumination contributions, including the direct illumination from the windows (area light) and lamps (area/volume lights), and the indirect illumination reflected from the wall or nearby sofa.
Our work is inspired by the early works in 2D importance sampling~\citep{ostromoukhov2004,wan2005}, in which the illumination contribution from the 2D environment map can be approximated by a set of directional lights (2D samples on the spherical environment map). In contrast, our work is {\em 3D importance sampling} that approximates the illumination contribution, from a given 3DGS, by a set of 3D point light sources (3D samples in a volume). 

With this approach, we developed an real-time hybrid renderer that first renders the 3DGS scene, and then render the inserted object illuminated  by the estimated virtual point lights (VPL). Since the estimated lights are defined in the 3D space rather than for a single environment map observed at a fixed location, the inserted object can be relit at any 3D location and from any viewpoint,  without repeatedly invoking a location-dependent, view-dependent generative illumination estimator as in existing methods~\citep{liang2026luxdit}. The representation incorporates semantic light-source constraints to guide direct illumination, while additional virtual point lights approximate indirect illumination. We first optimize light energy and then refine light colors with spatial consistency regularization, obtaining a shared lighting field that can be reused as inserted objects move through the scene.
Our contributions are summarized as follows:

\begin{itemize}
    \item Given a 3D Gaussian Splatting scene, we reconstruct a shared, scene-level 3D lighting field from multiple HDR probes for lighting-consistent mesh insertion. Unlike methods that rely on location-specific environment maps, our representation can be reused across object locations without re-estimating an HDR map after each movement.

    \item We introduce a unified sampling strategy that combines semantic light-source guidance with HDR importance sampling to construct a compact set of virtual point lights. A staged optimization of light energy and color encourages consistency across the lighting field.

    \item We develop a real-time hybrid rendering pipeline that integrates 3D Gaussian Splatting with mesh rendering and supports material-aware shading, self-shadowing, and relighting during interactive object movement. We construct a custom Blender-rendered mesh-insertion benchmark and evaluate our method on both this benchmark and the ComGS benchmark across diverse scenes and objects.
\end{itemize}

%% file: sec/2_formatting.tex
\section{Related Works}
\label{sec:formatting}

\subsection{3D Scene Lighting Estimation}
Scene lighting estimation aims to recover illumination from visual observations for inverse rendering, relighting, and augmented reality. Classical and learning-based methods estimate indoor or outdoor illumination from a single image, panorama, or video, commonly representing lighting as HDR environment maps, spherical harmonics, or parametric light sources~\citep{lin2002relighting,gardner2017learning,hold2017deep,somanath2021hdr,dastjerdi2023everlight,li2023spatiotemporally,xu2022rendering}. Recent generative methods further improve high-frequency illumination prediction by leveraging diffusion or video priors. DiffusionLight estimates HDR light probes by inpainting a chrome ball into the input image~\citep{phongthawee2024diffusionlight}, LuxDiT predicts HDR environment maps from images or videos using a diffusion transformer~\citep{liang2026luxdit}, and LiMo estimates spatiotemporal HDR illumination with explicit 3D conditioning and HDR merging~\citep{bolduc2026lighting}. These methods produce plausible lighting for target images, query points, or trajectories, but their predictions are typically tied to specific views or locations.
Recent 3D-aware lighting methods move towards spatially varying illumination. GaSLight represents spatial HDR lighting with Gaussian splats estimated from regular images~\citep{bolduc2025gaslight}, while relightable 3DGS methods decompose Gaussian appearance into geometry, material, visibility, shadow, transport, or illumination-related factors~\citep{liang2024gs,jiang2024gaussianshader,guo2024prtgs,chen2024gi,lai2025glossygs,ye20243d,sun2025svg,zheng2026ssd}. These methods are designed to relight or improve the reconstructed scene representation itself, often requiring modified Gaussian attributes, inverse rendering, or precomputed transport.
In contrast, our method estimates an external scene-level point-light configuration from an existing 3DGS scene. By querying the Gaussian scene at multiple spatial probes and optimizing a compact set of virtual point light sources, our approach recovers reusable illumination for downstream interactive object relighting.

\subsection{Illumination-Consistent Insertion}
Illumination-consistent insertion seeks to place virtual objects into images, videos, or reconstructed 3D scenes while matching the target environment's lighting, shadows, and appearance. Image-based and neural compositing methods estimate illumination and shadow cues from the target image to render or harmonize inserted objects~\citep{ren2026mv}. More recent methods exploit diffusion or generative priors for lighting-aware 3D insertion and harmonization~\citep{skorokhodov2025d3dr,yu2025transplat}. However, image-level harmonization and per-query lighting estimation do not directly provide a persistent 3D lighting representation for interactive object movement.
Object insertion in Gaussian scenes has recently received increasing attention. D3DR~\citep{skorokhodov2025d3dr} optimizes inserted 3DGS objects using diffusion priors to correct lighting and visual inconsistencies; TranSplat~\citep{yu2025transplat} transfers objects between Gaussian scenes with lighting-consistent relighting; ComGS studies efficient 3D object-scene composition with surface octahedral probes~\citep{gao2026comgs}; and LightHarmony3D predicts insertion-location HDR illumination and shadows for mesh insertion in 3DGS scenes~\citep{huang2026lightharmony3d}. These works highlight the importance of lighting-aware composition in reconstructed Gaussian environments. Our work shares this goal but focuses on scene-level lighting estimation. Instead of predicting a view-specific or location-specific illumination condition, we reconstruct a reusable spatial point-light configuration that  is independent of the viewing direction and mesh insertion location. This configuration is estimated once and reused across views and insertion locations.

%% file: sec/3_finalcopy.tex
\section{Methods}

\begin{figure}[t]
\begin{center}
\includegraphics[width=1.\linewidth]{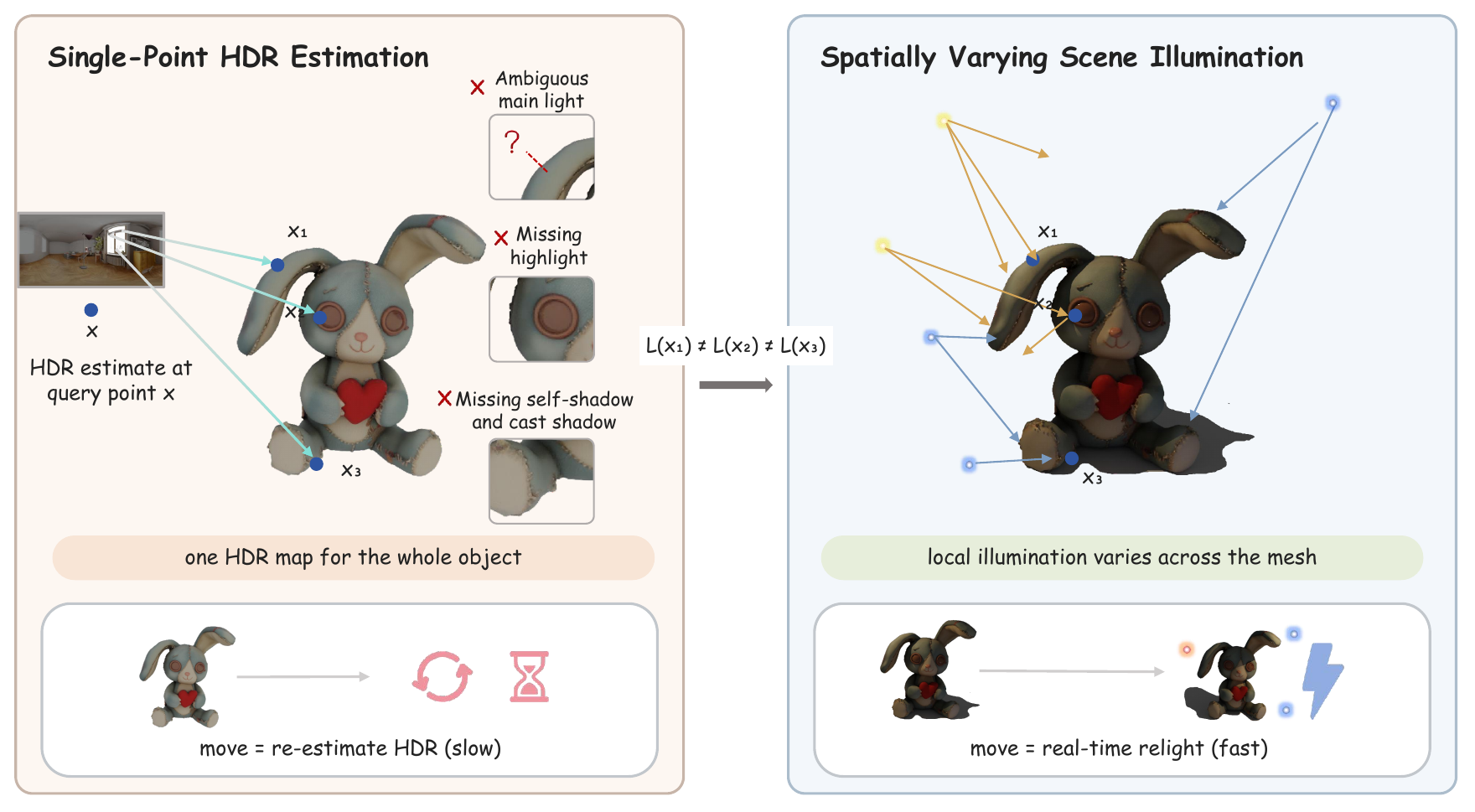}

\end{center}
\caption{Conceptual comparison between single-location HDR lighting and our spatial lighting field. Left: a single HDR map applies the same incident illumination to the entire object, limiting its ability to capture spatial lighting variations. Moving the object requires an updated local lighting estimate. Right: our shared 3D lighting field provides spatially varying illumination across the object surface and supports material-aware shading, shadowing and self-shadowing, and real-time relighting during object movement.}
\label{fig:introduction}
\end{figure}

\subsection{Preliminaries}

\begin{figure*}[t]
\begin{center}
\includegraphics[width=1.\linewidth]{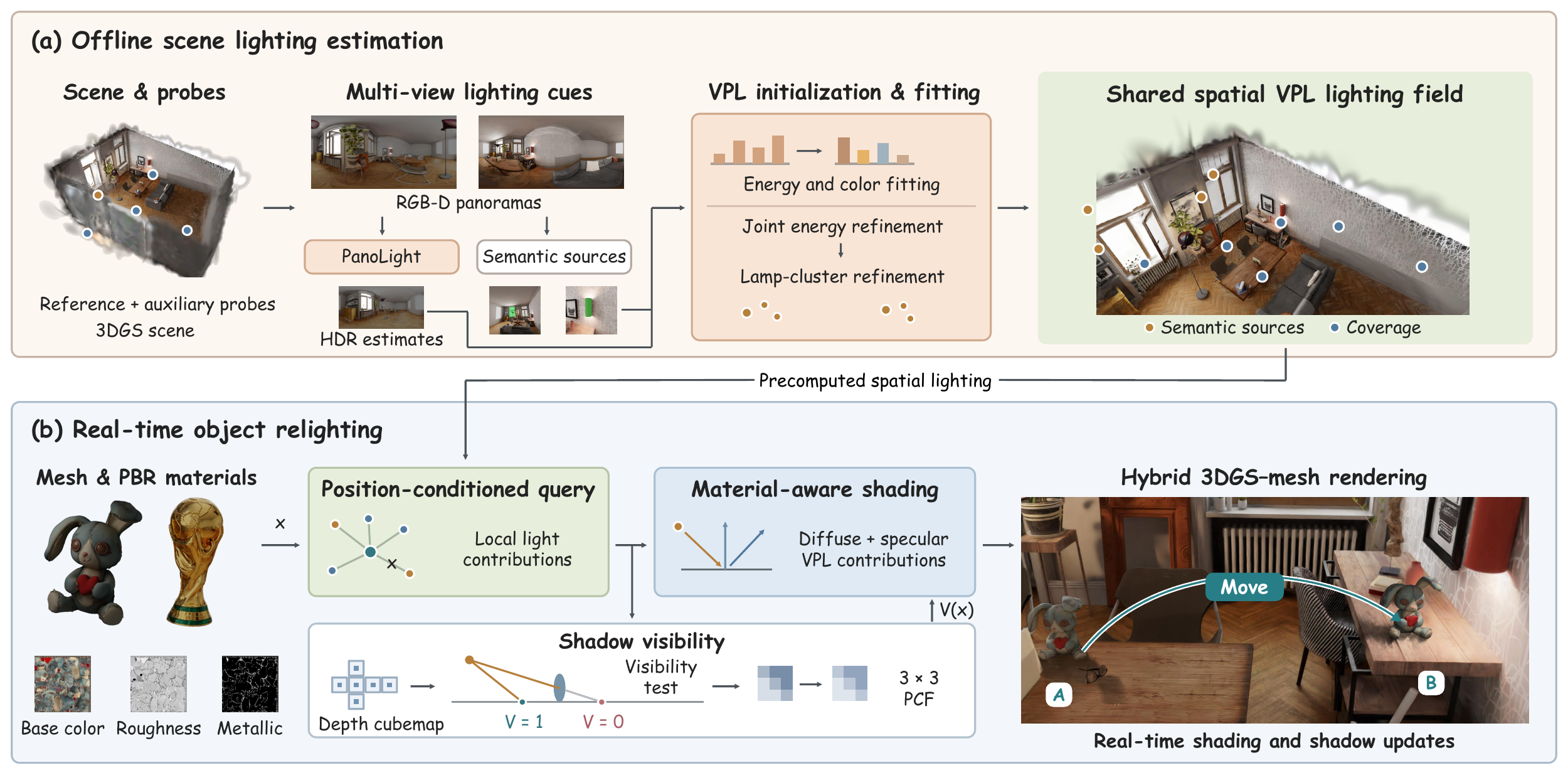}

\end{center}
\caption{Overview of our pipeline. \textbf{(a) Offline scene lighting estimation:} we render RGB-D panoramas at multiple probe locations in the 3DGS scene, estimate HDR illumination using PanoLight~\cite{gao2026comgs}, and identify semantic light sources. VPL energy and color optimization produces a shared spatial lighting representation with semantic source lights and additional lights for spatial coverage. \textbf{(b) Real-time interactive rendering:} we evaluate local VPL contributions at the object's current position and combine them with its PBR materials for shading. Depth cubemaps provide shadow visibility, with PCF filtering smoothing shadow boundaries. The resulting hybrid renderer supports real-time shading and shadow updates as the object moves through the scene.}
\label{fig:pipeline}
\end{figure*}

\textbf{3D Gaussian Splatting.}
A scene reconstructed from posed multi-view images can be represented by a
set of anisotropic 3D Gaussians~\citep{kerbl20233d}:
\[
\mathcal{G}=\{\mathcal{G}_i\}_{i=1}^{N_G},
\]
where each Gaussian is parameterized by its center
$\boldsymbol{\mu}_i\in\mathbb{R}^{3}$, covariance matrix
$\boldsymbol{\Sigma}_i\in\mathbb{R}^{3\times 3}$, opacity $\alpha_i$, and
view-dependent color $\mathbf{c}_i(\mathbf{v})$ represented by spherical
harmonics:
\[
\mathcal{G}_i=
\left(
\boldsymbol{\mu}_i,\boldsymbol{\Sigma}_i,\alpha_i,
\mathbf{c}_i(\mathbf{v})
\right).
\]
The covariance matrix is parameterized as
\[
\boldsymbol{\Sigma}_i
=
\mathbf{R}_i\mathbf{S}_i\mathbf{S}_i^{\top}\mathbf{R}_i^{\top},
\]
where $\mathbf{R}_i$ and $\mathbf{S}_i$ denote the rotation and scaling
parameters, respectively.

For a camera view, each 3D Gaussian is projected onto the image plane as a
2D Gaussian. The rendered color of a pixel or camera ray $\mathbf{r}$ is
computed using front-to-back alpha compositing:
\[
\mathbf{C}(\mathbf{r})
=
\sum_i T_i(\mathbf{r})\alpha_i'(\mathbf{r})
\mathbf{c}_i(\mathbf{v}),
\qquad
T_i(\mathbf{r})
=
\prod_{j<i}
\left(1-\alpha_j'(\mathbf{r})\right),
\]
where $\alpha_i'(\mathbf{r})$ denotes the projected opacity and the
Gaussians are ordered by their depth along the ray. This rasterization
process produces the view-dependent appearance of the reconstructed scene.

\subsection{Method Overview}

Our goal is to recover a reusable spatial lighting field from an existing 3DGS scene for lighting-consistent mesh insertion and real-time interaction. 
As shown in Fig.~\ref{fig:pipeline}, our framework consists of offline estimation and online rendering. During the offline stage, we estimate multi-probe HDR illumination using PanoLight~\cite{gao2026comgs} and optimize a compact set of VPLs with semantic light-source guidance. 
During the online stage, the shared lighting field provides spatially varying  diffuse and specular shading for the inserted mesh, while depth cubemaps provide shadow visibility with PCF filtering. The shaded object and its shadows are integrated with the Gaussian scene, supporting object movement without repetitive HDR estimation or VPL optimization.

\subsection{Multi-Probe Lighting Observations}

A reference probe and auxiliary probes are placed at valid locations within the reconstructed 3DGS scene, forming a probe set $\mathcal{Q}=\{\mathbf{q}_k\}_{k=1}^{K}$. At each probe, six perspective views along the positive and negative coordinate axes are rendered and assembled into an equirectangular RGB-D panorama:
\begin{equation}
    \mathcal{O}_k=(I_k,D_k,M_k),
\end{equation}
where $I_k$, $D_k$, and $M_k$ denote the RGB observation, depth, and validity mask, respectively.

We use PanoLight~\cite{gao2026comgs} to estimate an HDR illumination observation from each RGB panorama and its validity mask:
\begin{equation}
    H_k=\mathcal{R}_{\mathrm{HDR}}(I_k,M_k).
\end{equation}
The depth panorama is retained for geometric association rather than provided to the HDR estimator. Specifically, a valid panorama sample with world-space direction $\boldsymbol{\omega}$ is associated with the 3D position
\begin{equation}
    \mathbf{p}_k(\boldsymbol{\omega})
    =\mathbf{q}_k+D_k(\boldsymbol{\omega})\boldsymbol{\omega},
\end{equation}
where $D_k$ represents the distance along the corresponding ray. These spatially distributed HDR observations provide complementary illumination evidence for constructing a shared VPL representation.

\subsection{Semantic-Guided Spatial Lighting Reconstruction}

The multi-probe observations are compressed into a shared set of virtual point lights:
\begin{equation}
    \mathcal{V}
    =\{(\mathbf{p}_i,\mathbf{e}_i,s_i)\}_{i=1}^{N},
\end{equation}
where $\mathbf{p}_i$ is the light position, $\mathbf{e}_i\in\mathbb{R}_{+}^{3}$ is its linear RGB intensity, and $s_i$ indicates its semantic source association.

\paragraph{Semantic source localization.}
We identify windows and lamps in rendered scene views and propagate their masks across views using DEVA~\cite{cheng2023tracking}. Depth and camera poses lift these observations into a common world coordinate system. Windows are represented by planar regions, while lamps are represented by localized source regions. These geometric priors distinguish direct sources from surrounding surfaces and constrain the placement and energy allocation of source-associated VPLs.

\paragraph{Unified VPL initialization.}
Three complementary sampling strategies initialize the VPL candidates. Spatial coverage sampling distributes anchors across the observed scene geometry. HDR importance sampling prioritizes panorama directions according to their luminance and solid angle, with depth mapping the selected samples into 3D. Semantic sampling allocates additional candidates within the identified source regions, preventing spatially compact lights from being omitted. The resulting set contains both source-associated VPLs and additional VPLs that approximate illumination from the surrounding environment.

\paragraph{Staged lighting optimization.}
We first fit nonnegative VPL energies to illumination measurements derived from the HDR probes. For a probe position $\mathbf{q}_k$ and a unit normal $\mathbf{n}$, the observed irradiance is
\begin{equation}
    E_k(\mathbf{n})
    =\sum_{\boldsymbol{\omega}}
    H_k(\boldsymbol{\omega})
    [\mathbf{n}^{\top}\boldsymbol{\omega}]_{+}
    \Delta\Omega(\boldsymbol{\omega}),
\end{equation}
where $[a]_{+}=\max(a,0)$ and $\Delta\Omega$ denotes the pixel solid angle. Its VPL approximation is
\begin{equation}
    \widehat{E}_k(\mathbf{n})
    =\sum_{i=1}^{N}
    \frac{\mathbf{e}_i
    [\mathbf{n}^{\top}\boldsymbol{\omega}_{ki}]_{+}}
    {\|\mathbf{p}_i-\mathbf{q}_k\|_2^2+r_i^2},
\end{equation}
where $\boldsymbol{\omega}_{ki}$ points from $\mathbf{q}_k$ to $\mathbf{p}_i$, and $r_i$ regularizes the near-field contribution.

The reference probe anchors illumination scale and directionality, while auxiliary probes constrain spatial variation. Semantic associations guide energy allocation between direct sources and environment contributions. VPL chromaticities are then refined at fixed luminance, encouraging local color consistency. Subsequent energy refinement and bounded adjustments of lamp-associated clusters improve agreement with observations while preserving localized source geometry. Detailed optimization objectives, measurement weights, and solver settings are provided in the supplementary material.

\subsection{Real-Time Hybrid Rendering}

At runtime, the shared VPL field illuminates the inserted mesh according to its current position and PBR materials. For a surface point $\mathbf{x}$ with normal $\mathbf{n}$ and viewing direction $\boldsymbol{\omega}_o$, the outgoing radiance is approximated as
\begin{equation}
\begin{aligned}
    L_o(\mathbf{x},\boldsymbol{\omega}_o)
    = \sum_{i=1}^{N}
    &V_i(\mathbf{x})\,
    f_r(\mathbf{x},\boldsymbol{\omega}_i,\boldsymbol{\omega}_o)
    \cdot
    \frac{\mathbf{e}_i
    [\mathbf{n}^{\top}\boldsymbol{\omega}_i]_{+}}
    {d_i^2+r_i^2},
\end{aligned}
\end{equation}
where $d_i=\|\mathbf{p}_i-\mathbf{x}\|_2$ and
$\boldsymbol{\omega}_i=(\mathbf{p}_i-\mathbf{x})/d_i$. $V_i(\mathbf{x})$ denotes the visibility function.
The bidirectional reflectance distribution function (BRDF) $f_r$ accounts for diffuse and specular reflection using the mesh's base color, roughness, and metallic properties.

\paragraph{Shadow visibility.}
In theory, all VPLs should be taken into account in computing the visibility by computing a shadow map for each VPL.
However, in practice, we can limit the rendering cost by selecting a representative light source  and render the mesh into a six-face depth cubemap centered at that light. The representative light is selected based on its illumination contribution to the inserted mesh.  Visibility is determined by comparing the light-to-surface distance with the stored depth, using a bias to reduce self-shadowing artifacts. Weighted $3\times3$ percentage-closer filtering (PCF) smooths shadow boundaries. The resulting visibility modulates the associated source-light contributions; other VPL contributions remain unshadowed by this map. The same depth cubemap is used to compute  both the mesh self-shadowing and the shadow casting  on the Gaussian scene. Additional shadow visualizations for scenes with multiple
dominant light sources are provided in the supplementary material.

\paragraph{Hybrid composition and updates.}
The shaded mesh and its cast shadows are composed with the Gaussian scene according to their depth relationships. As the object moves, its surface positions, VPL directions and distances, and shadow maps are updated. The precomputed lighting field is reused throughout interaction, enabling real-time shading and shadow updates without repeating HDR estimation or VPL optimization.

%% file: sec/4_Experiments.tex
\section{Experiments}

We evaluate our method on the ComGS benchmark and a custom
Blender-rendered mesh-insertion benchmark.
Comparisons with existing methods assess the quality of
lighting-consistent object insertion and the rendering
efficiency during object motion.
Ablation studies further examine the contributions of
individual components.

\subsection{Experimental Setup}

\paragraph{Datasets.} 
We evaluate our method on the ComGS benchmark and a custom
mesh-insertion benchmark rendered using Blender's Cycles engine.
The ComGS benchmark comprises four scenes, each evaluated
with four inserted objects.
We use 72 views for each scene-object combination,
yielding 1,152 evaluation images in total.
Our custom benchmark comprises five indoor scenes with
diverse object geometries, materials, and lighting conditions.
For each scene, object-free images rendered with Cycles are
used to reconstruct the Gaussian scene and estimate its
illumination, while corresponding object-present renderings
provide ground-truth images for evaluation.
We select six calibrated views per scene, yielding
30 evaluation images.
Details of the scenes and objects in our custom benchmark
are provided in the supplementary material.

\begin{figure*}[t]
\begin{center}
\includegraphics[width=1.\linewidth]{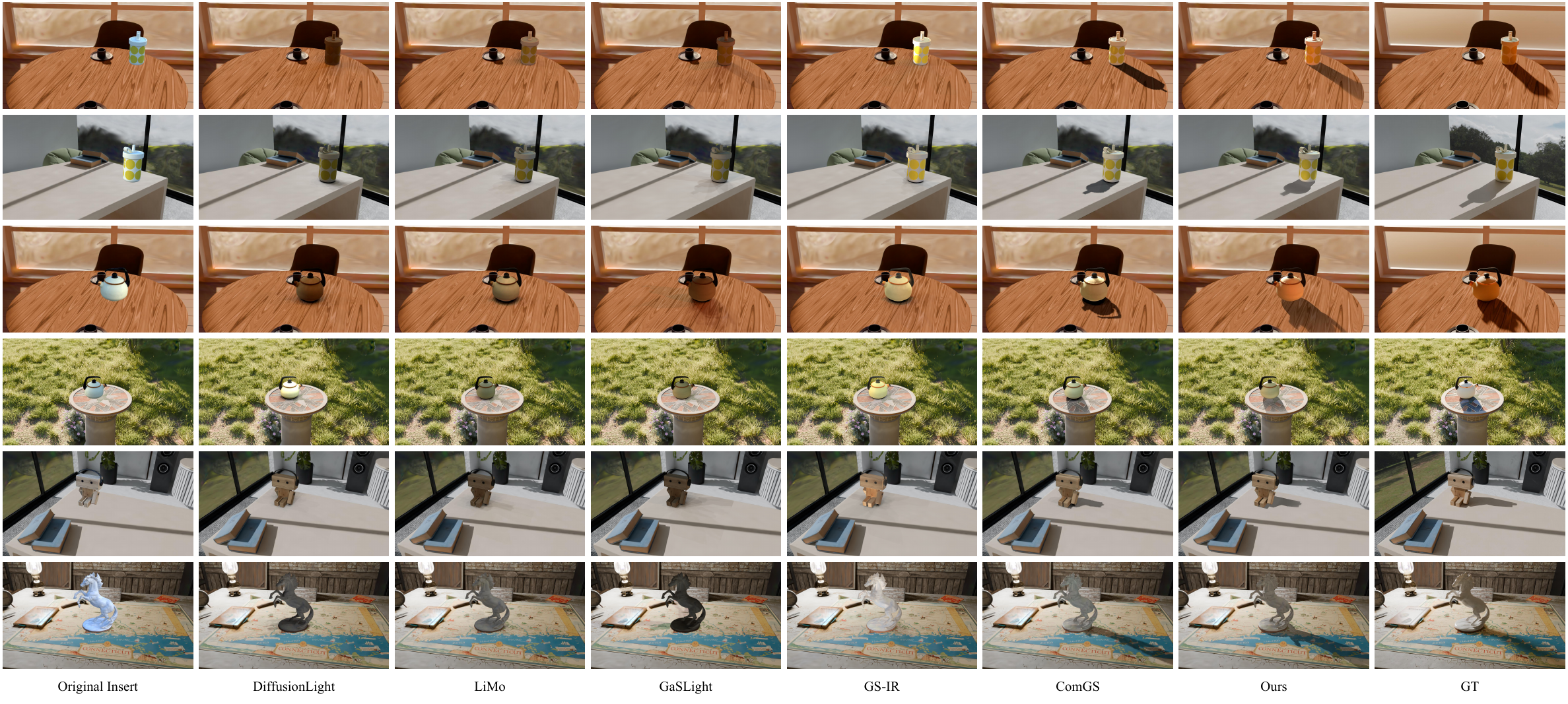}

\end{center}
\caption{Qualitative comparison on the ComGS benchmark.
Columns show Original Insert, DiffusionLight, LiMo,
GaSLight, GS-IR, ComGS, Ours, and ground truth.
Additional comparisons are provided in the supplementary material.}
\label{fig:compare_comgs}
\end{figure*}

\paragraph{Evaluation Metrics.}
We evaluate rendering quality on both datasets using
Peak Signal-to-Noise Ratio (PSNR), Structural Similarity
Index (SSIM), and Learned Perceptual Image Patch
Similarity (LPIPS)~\citep{zhang2018unreasonable}.
PSNR and SSIM measure pixel-level and structural similarity,
while LPIPS evaluates perceptual agreement.
Metrics are computed over both the full image and the
inserted-object region of interest (ROI), with the latter
focusing on object appearance rather than the shared background.
We report results separately for each dataset and compute
overall scores by equally averaging the two dataset means.
Rendering efficiency is measured in frames per second (FPS)
for static insertion and continuous object motion.
Moving FPS includes per-frame lighting and shadow updates.

\begin{figure*}[t]
\begin{center}
\includegraphics[width=1.\linewidth]{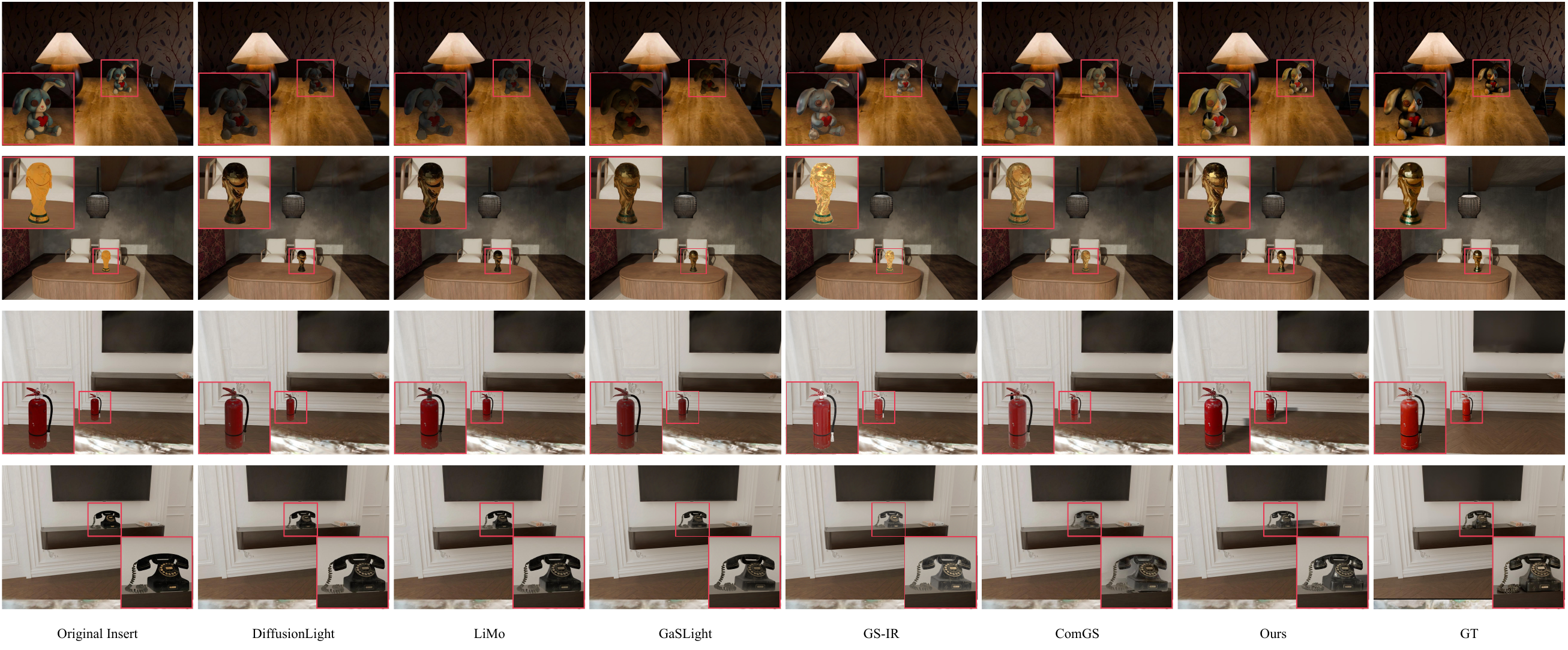}

\end{center}
\caption{Qualitative comparison on our custom benchmark
with diverse object geometries, materials, and lighting conditions.
Columns show Original Insert, DiffusionLight, LiMo,
GaSLight, GS-IR, ComGS, Ours, and ground truth.
Red boxes indicate the object regions shown in the enlarged views.
}
\label{fig:compare_custom}
\end{figure*}

\paragraph{Implementation Details.}
We fit the lighting field using one reference probe and
22 auxiliary probes per custom scene or 19--21 per ComGS scene.
The reference probe anchors illumination, while spatially
distributed auxiliary probes constrain its variation.
Detailed probe configurations are provided in the
supplementary material.
PanoLight estimates HDR illumination from rendered RGB
panoramas and validity masks.
HDR estimation and VPL optimization are performed offline
on an nVidia A800, and the resulting field is
reused during interaction.
Mesh shading uses base color, roughness, and metallic
attributes, with depth cubemaps and PCF filtering for shadows.
FPS is measured at 1,920$\times$1,080 on an nVidia RTX 3090,
taking the median over three GPU-synchronized timing
windows after warm-up and excluding loading and preprocessing.

\begin{table}[t]
\centering
\caption{Rendering quality on the ComGS benchmark.
Best and second-best results are bold and underlined.}
\label{tab:comgs_quality}
\setlength{\tabcolsep}{3pt}
\renewcommand{\arraystretch}{1.1}
\resizebox{\columnwidth}{!}{%
\begin{tabular}{lrrrrrr}
\toprule
& \multicolumn{3}{c}{Full image}
& \multicolumn{3}{c}{Object ROI} \\
\cmidrule(lr){2-4}\cmidrule(lr){5-7}
Method
& PSNR$\uparrow$ & SSIM$\uparrow$ & LPIPS$\downarrow$
& PSNR$\uparrow$ & SSIM$\uparrow$ & LPIPS$\downarrow$ \\
\midrule
Original Insert
& 22.42 & 0.8612 & 0.1565
& 11.32 & 0.6156 & 0.2926 \\
DiffusionLight
& 22.05 & 0.8607 & 0.1559
& 11.35 & 0.6340 & 0.2630 \\
LiMo-Video
& 22.27 & 0.8621 & 0.1550
& 10.85 & 0.6411 & 0.2603 \\
GaSLight
& 21.46 & 0.8588 & 0.1571
& 8.64 & 0.5860 & 0.2912 \\
GS-IR
& 23.05 & 0.8617 & 0.1557
& 13.10 & 0.6502 & 0.2497 \\
ComGS
& \underline{24.62} & \underline{0.8653} & \underline{0.1520}
& \underline{16.22} & \underline{0.7326} & \underline{0.1972} \\
Ours
& \textbf{25.34} & \textbf{0.8670} & \textbf{0.1498}
& \textbf{16.35} & \textbf{0.7333} & \textbf{0.1966} \\
\bottomrule
\end{tabular}%
}
\end{table}

\paragraph{Compared Methods.}
We compare our method with six alternatives.
\textbf{Original Insert} directly composites the object
into the scene without scene-specific relighting.
\textbf{DiffusionLight}~\citep{phongthawee2024diffusionlight}
estimates an HDR environment map from a single scene observation.
\textbf{LiMo}~\citep{bolduc2026lighting} recovers spatially
varying HDR illumination from image sequences with
geometric conditioning.
\textbf{GaSLight} ~\citep{bolduc2025gaslight} %
represents spatially varying illumination using HDR Gaussians.
\textbf{GS-IR}~\citep{liang2024gs} %
recovers scene lighting and material properties through
inverse rendering.
We adapt both methods to shade inserted objects using
their known material attributes.
\textbf{ComGS}~\citep{gao2026comgs} estimates scene illumination
for object insertion from a Gaussian representation.
Within each benchmark, all methods use the same object
geometry, poses, material settings, evaluation views,
and output resolution.

\subsection{Comparison with Existing Methods}

\paragraph{Quantitative Comparison.}
Tables~\ref{tab:comgs_quality} and~\ref{tab:custom_quality}
report offline rendering quality using full-image and
object-ROI metrics.
Our method performs best across all six metrics on ComGS
and achieves the highest full-image PSNR and all three
ROI scores on our custom benchmark.
LiMo performs better in full-image SSIM and LPIPS
on the custom benchmark.
Our method also achieves the best full-image quality
when averaged equally over both datasets
(Table~\ref{tab:overall_comparison}).

Runtime evaluation covers all five custom scenes and four
representative ComGS scene--object combinations.
Our method achieves 40.28 FPS even when object moves,
compared with 18.39 FPS for GaSLight and 37.07 FPS for GS-IR.
This is close to its static rate of 40.33 FPS,
indicating little additional motion-update cost.
Although some baselines render faster statically,
ours achieves the highest moving FPS among the evaluated
pipelines supporting lighting and shadow updates.
The symbol ``$\times$'' denotes the functionality is not supported
by the evaluated pipeline.
For GaSLight and GS-IR, runtime measurements include
shadows, while quality scores retain the earlier offline
configuration.

\begin{table}[t]
    \centering
    \caption{Rendering quality on our custom benchmark.
Best and second-best results are bold and underlined.}
    \label{tab:custom_quality}
    \setlength{\tabcolsep}{3pt}
    \renewcommand{\arraystretch}{1.1}
    \resizebox{\columnwidth}{!}{%
        \begin{tabular}{@{}lrrrrrr@{}}
            \toprule
            & \multicolumn{3}{c}{Full image}
            & \multicolumn{3}{c}{Object ROI} \\
            \cmidrule(lr){2-4}\cmidrule(lr){5-7}
            Method
            & PSNR$\uparrow$ & SSIM$\uparrow$ & LPIPS$\downarrow$
            & PSNR$\uparrow$ & SSIM$\uparrow$ & LPIPS$\downarrow$ \\
            \midrule
            Original Insert
            & 26.40 & 0.8881 & 0.1914
            & 13.92 & 0.5841 & 0.2552 \\
            DiffusionLight
            & 26.79 & 0.8880 & 0.1915
            & 14.96 & 0.5839 & 0.2554 \\
            LiMo
            & \underline{26.89} & \textbf{0.8891} & \textbf{0.1907}
            & \underline{15.46} & \underline{0.6175} & \underline{0.2236} \\
            GaSLight
            & 26.76 & 0.8882 & 0.1914
            & 15.17 & 0.6026 & 0.2344 \\
            GS-IR
            & 26.04 & 0.8873 & 0.1920
            & 13.17 & 0.5458 & 0.2729 \\
            ComGS
            & 26.65 & 0.8879 & 0.1914
            & 14.69 & 0.5723 & 0.2447 \\
            Ours
            & \textbf{27.09} & \underline{0.8886} & \underline{0.1912}
            & \textbf{17.06} & \textbf{0.6397} & \textbf{0.1933} \\
            \bottomrule
        \end{tabular}%
    }
\end{table}

\begin{table}[t]
\centering
\caption{Overall quality and rendering efficiency.
Best quality scores and highest FPS are bold.}
\label{tab:overall_comparison}
\setlength{\tabcolsep}{4pt}
\renewcommand{\arraystretch}{1.08}
\resizebox{\columnwidth}{!}{%
\begin{tabular}{@{}lccccc@{}}
\toprule
& \multicolumn{3}{c}{Quality}
& \multicolumn{2}{c}{FPS$\uparrow$} \\
\cmidrule(lr){2-4}\cmidrule(lr){5-6}
Method
& PSNR$\uparrow$
& SSIM$\uparrow$
& LPIPS$\downarrow$
& Static
& Moving \\
\midrule
Original Insert
& 24.41 & 0.8746 & 0.1740
& \textbf{67.98} & $\times$ \\
DiffusionLight
& 24.42 & 0.8744 & 0.1737
& 52.78 & $\times$ \\
LiMo
& 24.58 & 0.8756 & 0.1729
& 52.70 & $\times$ \\
GaSLight
& 24.11 & 0.8735 & 0.1742
& 46.75 & 18.39 \\
GS-IR
& 24.55 & 0.8745 & 0.1738
& 37.18 & 37.07 \\
ComGS
& 25.64 & 0.8766 & 0.1717
& 51.31 & $\times$ \\
Ours
& \textbf{26.21} & \textbf{0.8778} & \textbf{0.1705}
& 40.33 & \textbf{40.28} \\
\bottomrule
\end{tabular}%
}
\end{table}

\begin{figure*}[t]
\begin{center}
\includegraphics[width=1.\linewidth]{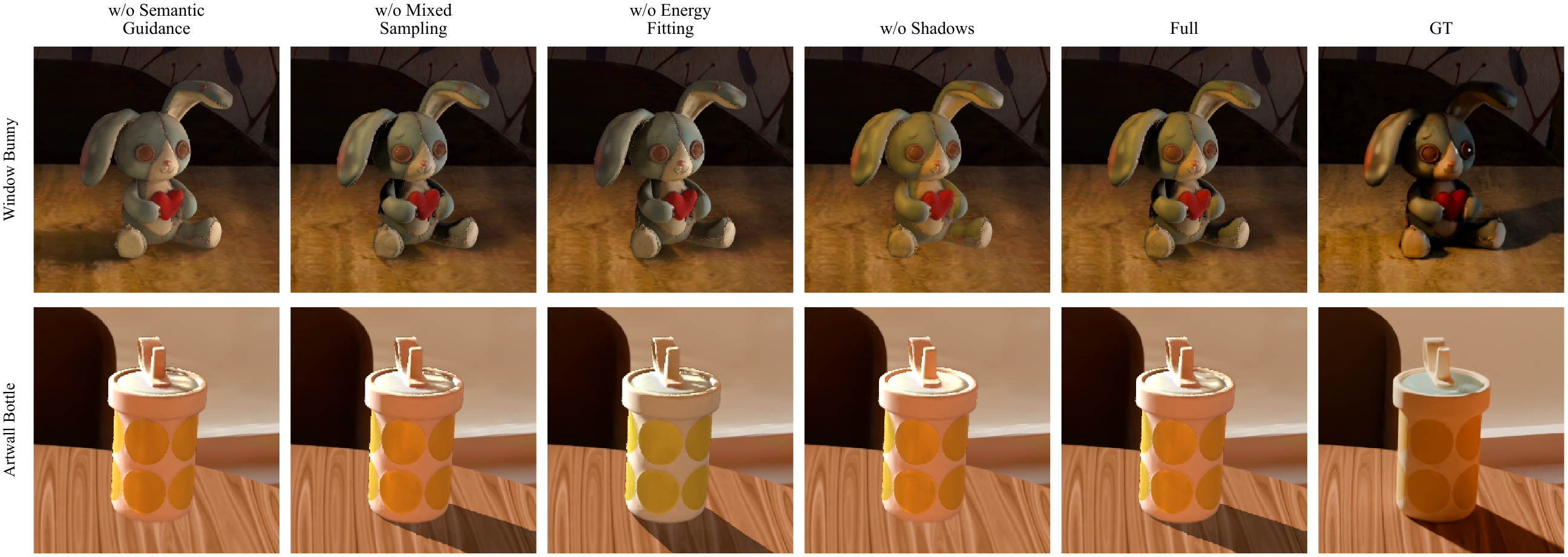}

\end{center}
\caption{Qualitative ablation study on Window Bunny (top)
and Artwall Bottle (bottom).
Columns show variants without semantic guidance, mixed
sampling, energy fitting, and shadows, followed by the
full method and ground truth.
The comparisons illustrate the effects of individual
components on object brightness, color, shading contrast,
and material highlights.}
\label{fig:ablation}
\end{figure*}

\paragraph{Qualitative Comparison.}
Figures~\ref{fig:compare_comgs} and~\ref{fig:compare_custom}
present visual comparisons on the two benchmarks.
\textbf{Original Insert} exhibits mismatched brightness and color,
making the objects appear inconsistent with their surroundings.
The relighting baselines improve overall consistency,
but differences remain in shading contrast, highlights,
and shadow appearance.
On ComGS, our results generally better match the warm
color response in indoor scenes and the surface shading
under outdoor illumination.
These examples highlight the importance of reproducing
both overall brightness and its distribution across the object.

The custom scenes further reveal differences across materials.
For the bunny under the desk lamp, our method preserves details in illuminated regions while producing plausible shading and self-shadowing. 
In contrast, several baseline results appear overly dark and/or lack of shadowing and self-shadowing.
For the trophy, it better balances bright reflections
with darker surface regions, preserving its metallic appearance.
The telephone and fire extinguisher also show improved
agreement with the ground-truth shading and material response.
Although fine reflection and shadow details remain imperfect,
these results indicate more consistent visual integration
across the illustrated scenes.

\subsection{Ablation Study}

We ablate semantic guidance, mixed sampling, energy fitting,
and shadows while keeping other settings unchanged.
Table~\ref{tab:overall_ablation} reports full-image metrics
averaged equally over the five custom scenes and 16 ComGS
combinations.
The full method performs best across all three metrics.
Removing semantic guidance or mixed sampling reduces PSNR
from 26.21~dB to 25.22~dB and 25.25~dB, respectively.
Without energy fitting, LPIPS increases to 0.1715,
the largest perceptual degradation.
Removing shadows reduces PSNR to 25.39dB.

\begin{table}[t]
    \centering
    \caption{Full-image ablation results averaged equally
    across all five custom scenes and all 16 ComGS
    combinations. Best results are highlighted in bold.}
    \label{tab:overall_ablation}
    \setlength{\tabcolsep}{5pt}
    \resizebox{\columnwidth}{!}{%
    \begin{tabular}{@{}lccc@{}}
        \toprule
        Method & PSNR$\uparrow$ & SSIM$\uparrow$ & LPIPS$\downarrow$ \\
        \midrule
        w/o Semantic Guidance & 25.22 & 0.8770 & 0.1714 \\
        w/o Mixed Sampling
            & 25.25 & 0.8769 & 0.1707 \\
        w/o Energy Fitting & 25.86 & 0.8768 & 0.1715 \\
        w/o Shadows & 25.39 & 0.8775 & 0.1708 \\
        \midrule
        Full & \textbf{26.21 }& \textbf{0.8778 }& \textbf{0.1705} \\
        \bottomrule
    \end{tabular}%
    }
\end{table}

Figure~\ref{fig:ablation} shows results on Window Bunny
and Artwall Bottle.
For the bunny, removing semantic guidance or energy fitting
alters brightness and warm color response, while disabling
shadows makes recessed regions overly bright.
For the bottle, removing energy fitting changes the body
color and lid reflections; other variants show subtler differences.
The full method better balances these cues, although
highlight intensity and shadow contrast still differ
from the ground truth.

%% file: sec/5_Conclusion.tex
\section{Conclusion}

We presented a reusable VPL lighting field integrating multi-probe
HDR observations, semantic guidance, and mixed sampling for
lighting-consistent object insertion and real-time relighting
in Gaussian Splatting scenes.
Experiments on both benchmarks show improved overall quality,
with 40.28 FPS during object motion.
However, object-to-scene light transport is not explicitly modeled,
and fine reflections and shadow boundaries remain imperfect.
Future work will improve light transport and visibility modeling
while maintaining interactive performance.

%% file: sec/X_suppl.tex
\clearpage
\setcounter{page}{1}
\maketitlesupplementary

This supplementary material provides dataset details,
implementation settings, complete comparisons, additional
ablation and shadow analyses, runtime results, and limitations.

\section{Dataset Details}
\label{sec:supp_datasets}

\subsection{Custom Benchmark}
\label{sec:supp_custom_dataset}

\begin{figure*}[t]
    \centering
    \includegraphics[width=\textwidth]{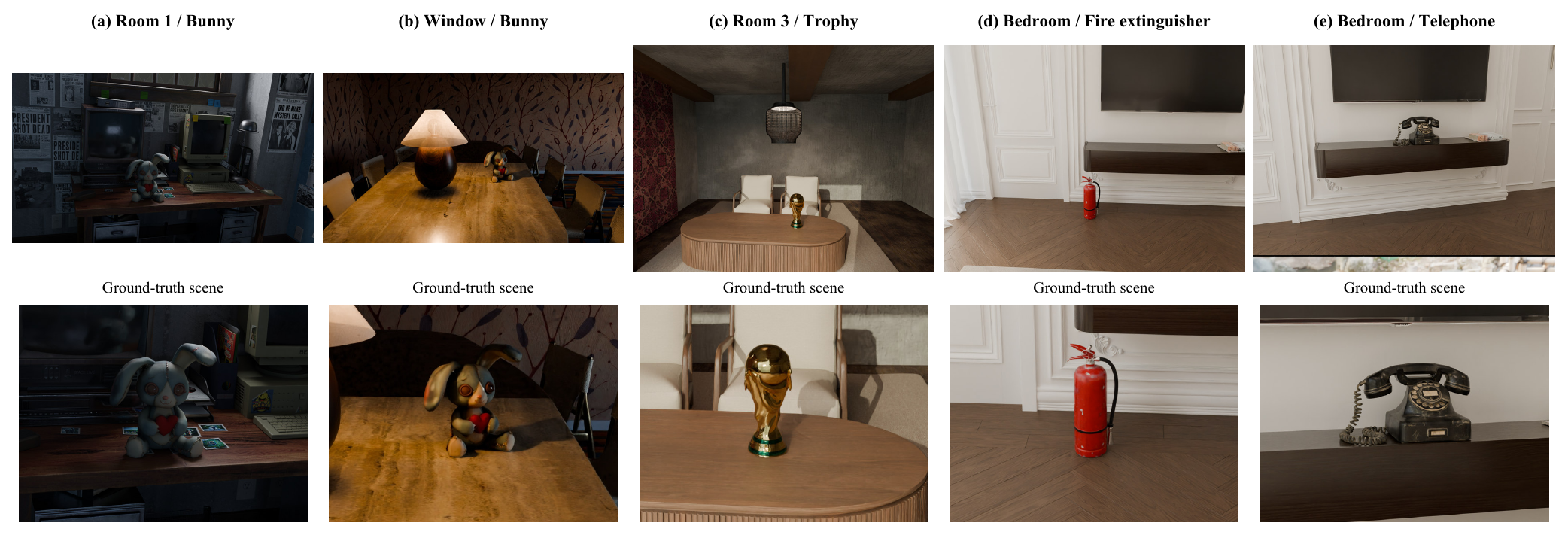}
    \caption{Overview of our custom Cycles-rendered benchmark.
    The top row shows ground-truth images of the five
    scene--object configurations, and the bottom row shows
    enlarged object regions from the same views.
    The examples cover different geometries, material
    appearances, and indoor lighting conditions.}
    \label{fig:supp_custom_dataset}
\end{figure*}

Our custom benchmark comprises five indoor scene--object
configurations, as illustrated in
Figure~\ref{fig:supp_custom_dataset}: two bunny configurations
(Room 1 and Window), a trophy in Room 3, and a fire
extinguisher and a telephone in two bedroom configurations.
These examples cover different object geometries and material
appearances, including textured surfaces and metallic
reflections, under varying indoor illumination.

The benchmark is constructed using Blender's Cycles renderer.
Object-free images are used to reconstruct the Gaussian scenes
and estimate illumination, while corresponding object-present
renderings provide ground truth.
Each configuration is evaluated from six calibrated camera
views, yielding 30 evaluation images in total.
Within each configuration, all methods share the same object
geometry, placement, material attributes, evaluation cameras,
and output resolution.
Figure~\ref{fig:supp_custom_dataset} presents one ground-truth
view per configuration and an enlarged region of the inserted
object.

\subsection{ComGS Benchmark}
\label{sec:supp_comgs_dataset}

\begin{figure*}[t]
    \centering
    \includegraphics[width=\textwidth]{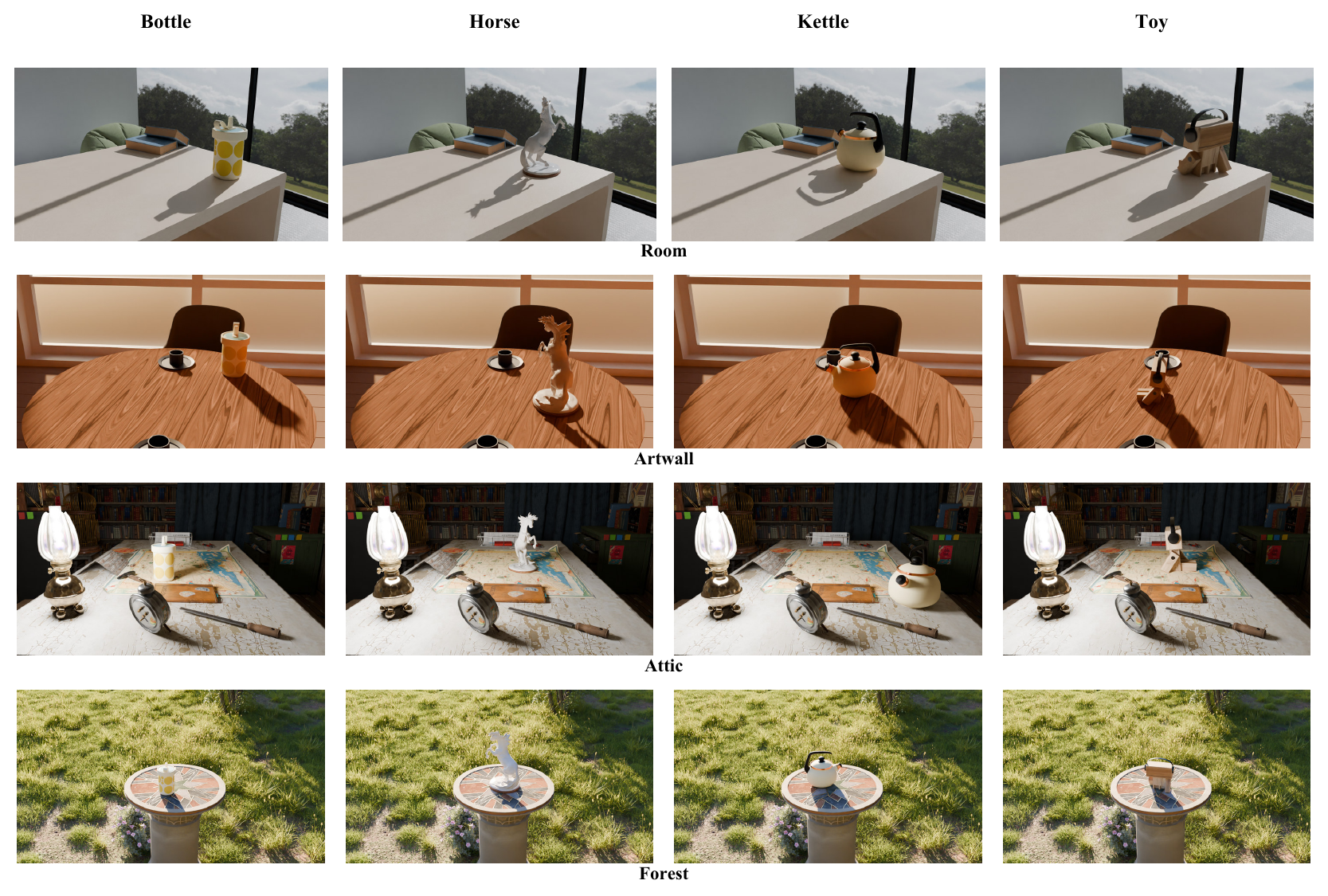}
    \caption{Overview of all 16 ComGS scene--object
    combinations. Rows show Room, Artwall, Attic, and Forest;
    columns show Bottle, Horse, Kettle, and Toy.
    All images are ground-truth renderings, with a shared
    camera view across the four objects within each scene.}
    \label{fig:supp_comgs_dataset}
\end{figure*}

The ComGS benchmark contains four scenes
(Room, Artwall, Attic, and Forest) and four objects
(Bottle, Horse, Kettle, and Toy).
We evaluate all 16 scene--object combinations, shown in
Figure~\ref{fig:supp_comgs_dataset}.
The three indoor scenes and one outdoor scene allow the
same objects to be evaluated under different illumination
conditions.
Each combination contains 72 matched evaluation views,
giving 1,152 images per method.
All methods are compared against the corresponding
ground-truth images using the same camera views.

The accompanying offline comparison video presents these
views sequentially while keeping the inserted object fixed.
This multi-view comparison evaluates appearance across
viewpoints and is distinct from real-time relighting
during object motion.

\section{Implementation Details}
\label{sec:supp_implementation}

\subsection{Probe Placement and Configuration}
\label{sec:supp_probes}

\begin{figure*}[t]
    \centering
    \includegraphics[width=\textwidth]
    {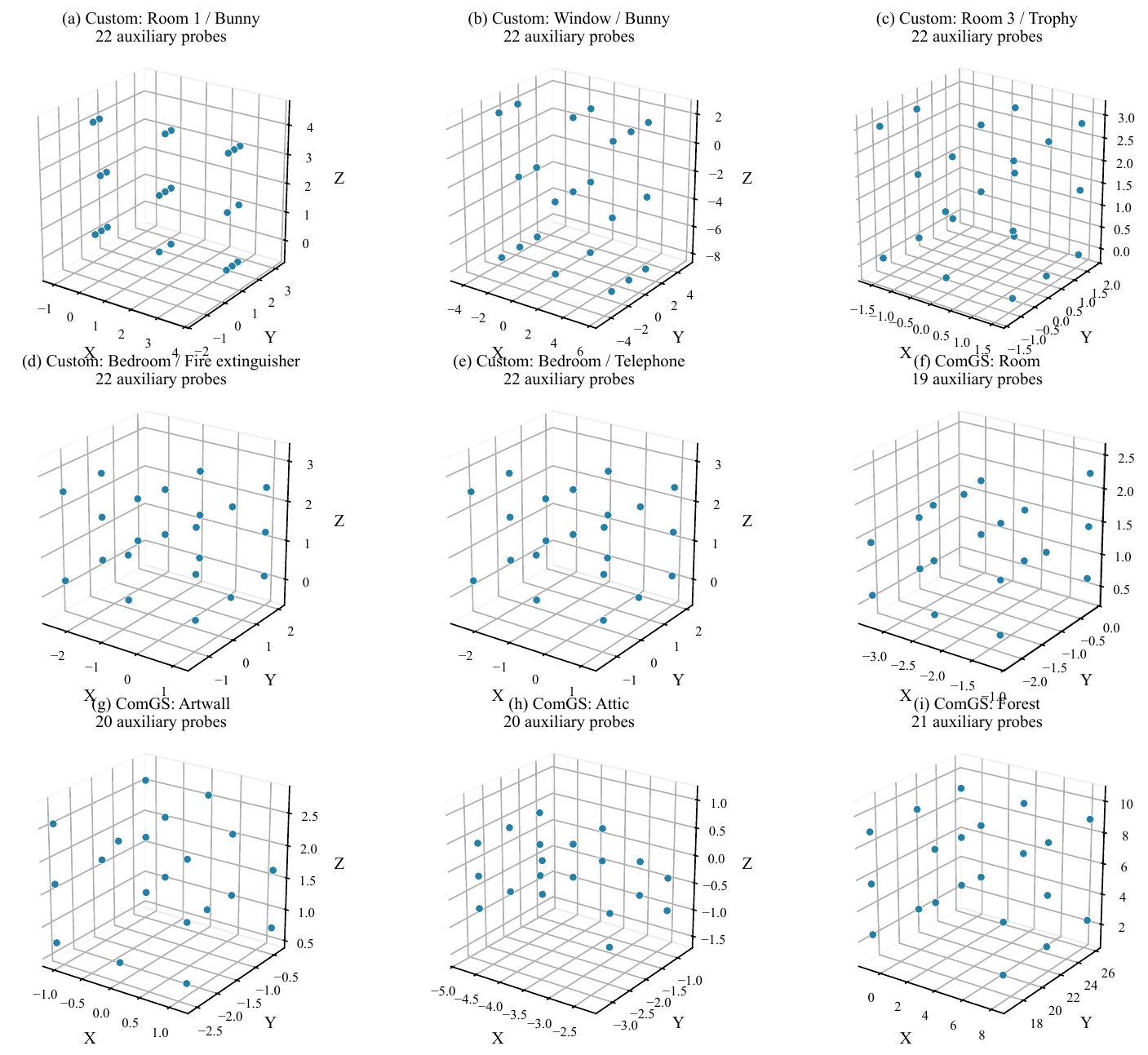}
    \caption{Spatial distribution of auxiliary probes used
    for lighting fitting in the five custom configurations
    and four ComGS scenes.
    Each panel uses its own scene coordinate system with
    equal scaling along the three axes; scales are not
    shared across panels.
    Reference probes and VPL positions are not shown.}
    \label{fig:supp_probe_layouts}
\end{figure*}

Our lighting representation is estimated from one reference
probe and spatially distributed auxiliary probes.
The reference probe anchors the illumination scale and
directional distribution, while auxiliary observations
constrain spatial variation.
Table~\ref{tab:supp_probe_counts} summarizes the probes used
for lighting fitting, and Figure~\ref{fig:supp_probe_layouts}
shows the auxiliary probe locations.
Each custom configuration uses 22 auxiliary probes;
the ComGS scenes use 19--21.
The two bedroom configurations share an auxiliary layout
but use separate reference locations.

For ComGS, auxiliary probe candidates are placed on a
$3\times3\times3$ grid.
The initial bounds are determined by the 15th and 85th
percentiles of camera positions along each axis and expanded
to include all object-placement centers with a margin of
0.25 scene units.
A minimum half-extent of 0.35 scene units is imposed along
each axis to avoid degenerate grids.
Candidates are filtered using the reconstructed geometry.
A panorama sample is valid when its accumulated opacity
exceeds 0.5 and its ray distance is finite and greater than
0.05 scene units.
Candidates are rejected when valid samples cover less than
8\% of the panorama or when the 10th percentile of valid
ray distances is below 0.12 scene units.
The figure and table report only auxiliary probes used
for fitting, rather than all grid candidates.

RGB observations, depth, and probe locations are expressed
in a consistent scene coordinate system.
PanoLight estimates HDR illumination from the RGB panorama
and validity mask, while depth associates panorama samples
with scene geometry.
Camera-axis depth is converted to ray distance before
lifting samples into three-dimensional positions.
Probe locations and HDR observations remain fixed during
interaction: object movement changes the evaluation of
the shared VPL field without requiring new probe rendering
or HDR estimation.

\begin{table}[t]
    \centering
    \caption{Probe counts used for lighting fitting.
    Total includes reference and auxiliary probes.}
    \label{tab:supp_probe_counts}
    \setlength{\tabcolsep}{4pt}
    \renewcommand{\arraystretch}{1.08}
    \resizebox{\columnwidth}{!}{%
    \begin{tabular}{@{}llrrr@{}}
        \toprule
        Dataset & Scene / object
        & Reference & Auxiliary & Total \\
        \midrule
        Custom & Room 1 / Bunny
        & 1 & 22 & 23 \\
        & Window / Bunny
        & 1 & 22 & 23 \\
        & Room 3 / Trophy
        & 1 & 22 & 23 \\
        & Bedroom / Fire extinguisher
        & 1 & 22 & 23 \\
        & Bedroom / Telephone
        & 1 & 22 & 23 \\
        \midrule
        ComGS & Room
        & 1 & 19 & 20 \\
        & Artwall
        & 1 & 20 & 21 \\
        & Attic
        & 1 & 20 & 21 \\
        & Forest
        & 1 & 21 & 22 \\
        \bottomrule
    \end{tabular}%
    }
\end{table}

\subsection{VPL Initialization and Optimization}
\label{sec:supp_optimization}

\paragraph{Candidate initialization.}
VPL candidates combine spatial coverage, HDR importance,
and semantic source sampling.
Coverage samples retain spatially distributed anchors,
while HDR importance samples emphasize directions with
large illumination contributions.
Valid depth observations lift these samples into the
scene coordinate system.
Semantic candidates are placed within the identified
window regions and lamp volumes.
Windows retain a spatially extended distribution,
whereas lamp candidates are constrained to localized
source regions.

\paragraph{Initial energy fitting.}
For fixed candidate positions, lighting estimation is
linear in the VPL intensities.
Let $\mathbf{A}_k$ denote the geometric transport matrix
at probe $k$, and let $\mathbf{b}_k$ contain the
corresponding HDR-derived luminance measurements.
The measurements include integrated illumination,
cosine-weighted irradiance, and directional aggregates.
The initial nonnegative energy fit takes the form
\begin{equation}
    \min_{\mathbf{e}\geq 0}
    \sum_k
    \left\|
        \mathbf{W}_k
        (\mathbf{A}_k\mathbf{e}-\mathbf{b}_k)
    \right\|_2^2,
    \label{eq:supp_initial_energy}
\end{equation}
where $\mathbf{W}_k$ normalizes measurement magnitudes
and controls the relative influence of the probes.
Source-associated and environment candidates are
initially fitted separately, and their integrated
contributions are normalized against the reference
HDR observation.
The resulting systems are solved using nonnegative
least squares.

\paragraph{Color refinement.}
Color refinement preserves the fitted luminance of each
active VPL.
Let $\boldsymbol{\ell}=(0.2126,0.7152,0.0722)^\top$
and define
\begin{equation}
    e_i=\boldsymbol{\ell}^{\top}\mathbf{e}_i,
    \qquad
    \mathbf{q}_i=
    \frac{\boldsymbol{\ell}\odot\mathbf{e}_i}{e_i}.
\end{equation}
Thus, $\mathbf{q}_i$ is nonnegative and its components
sum to one.
Stacking these vectors into $\mathbf{Q}$, we minimize
the following objective subject to $\mathbf{q}_i\geq0$
and $\mathbf{1}^{\top}\mathbf{q}_i=1$:
\begin{equation}
    \|\mathbf{D}\mathbf{Q}-\mathbf{T}\|_F^2
    +\lambda_c\|\mathbf{R}\mathbf{Q}\|_F^2
    +\lambda_p\|\mathbf{Q}-\mathbf{Q}_0\|_F^2.
    \label{eq:supp_color_refinement}
\end{equation}
Here, $\mathbf{D}$ contains normalized transport
coefficients, $\mathbf{T}$ contains target chromaticities,
and $\mathbf{R}$ measures differences between neighboring
lighting queries around the reference location.
The final term discourages unnecessary changes from the
initial colors.
We use accelerated projected-gradient updates, projecting
each VPL chromaticity onto the probability simplex.
This regularizer encourages local color consistency;
it does not enforce globally uniform illumination.

\paragraph{Joint energy refinement.}
For the custom benchmark, a subsequent refinement
redistributes energy between source-associated and
environment VPLs while preserving their total contribution
at the reference probe.
Let $a_i$ be the reference transport coefficient,
$E_{\mathrm{ref}}$ the fixed total contribution, and
$u_i=a_i e_i/E_{\mathrm{ref}}$.
We minimize the following objective over $\mathbf{u}$,
subject to $\mathbf{u}\geq0$ and
$\mathbf{1}^{\top}\mathbf{u}=1$:
\begin{equation}
    \|\mathbf{D}_e\mathbf{u}-\mathbf{b}_e\|_2^2
    +\lambda_e(\mathbf{m}^{\top}\mathbf{u})^2
    +\lambda_u\|\mathbf{u}-\mathbf{u}_0\|_2^2.
    \label{eq:supp_joint_energy}
\end{equation}
Here, $\mathbf{D}_e$ and $\mathbf{b}_e$ are the weighted
transport matrix and target measurements after
normalization by the reference contribution, and
$\mathbf{m}$ indicates environment VPLs.
The environment penalty discourages excessive energy
allocation to these candidates without imposing a fixed
budget for each semantic source.
The reference probe and the auxiliary fitting probes
receive equal total data weights of $0.5$.
We use $\lambda_e=1$, $\lambda_u=10^{-4}$, and
6,000 accelerated projected-gradient iterations.

\paragraph{Lamp-cluster refinement.}
For the custom configurations, lamp-associated clusters
are aligned to their localized source centers, and their
offsets from these centers are scaled by $0.35$.
VPL intensities are compensated for the resulting distance
changes to preserve each light's incident RGB contribution
at the reference location.
Window candidates retain their area distribution.
The resulting VPL positions and intensities are fixed
during interactive rendering.

\subsection{Rendering and Baseline Adaptation}
\label{sec:supp_rendering}

\paragraph{Hybrid rendering.}
The Gaussian representation provides the scene background,
while inserted objects are rendered using their geometry
and known material attributes.
Base color, roughness, and metallic parameters determine
the diffuse and specular responses.
Our renderer evaluates VPL contributions at mesh surface
positions and combines the shaded mesh with the Gaussian
scene according to their depth relationships.
The Gaussian appearance remains fixed during interaction,
apart from the composited shadows cast by the inserted
object.

\paragraph{Shadow visibility.}
A representative source is selected according to its
illumination contribution to the inserted object.
The mesh is rendered into a six-face depth cubemap
centered at this source.
Visibility is evaluated by comparing the light-to-surface
distance with the stored depth, using a depth bias to
reduce self-shadowing artifacts.
Weighted $3\times3$ percentage-closer filtering smooths
the resulting shadow boundaries.

The cubemap supports both mesh self-shadowing and
shadows cast onto the Gaussian scene.
Its visibility modulates the associated source-light
contributions, while other VPL contributions remain
unshadowed by this map.
This approximation avoids rendering a separate shadow
map for every VPL.
During object motion, the mesh transformation, local
lighting contributions, and shadow cubemap are updated,
while the estimated lighting field is reused.

\paragraph{GaSLight adaptation.}
GaSLight provides a spatial HDR lighting representation.
For the custom benchmark, we query illumination at the
inserted object's center and convert the resulting HDR
map to the coordinate convention of the mesh renderer.
The object's known material attributes are then used
for shading.
For the ComGS benchmark, the queried illumination is
integrated into the common object-composition pipeline.
During moving-object runtime evaluation, the lighting
query is updated at the object's current location,
and shadow computation is included in the measured
frame time.

\paragraph{GS-IR adaptation.}
GS-IR is adapted to shade inserted objects with known
materials rather than re-estimating their reflectance.
For the custom offline evaluation, the mesh renderer
exports visible surface positions, normals, and material
attributes.
These surface samples are shaded using the recovered
GS-IR lighting representation and then composed with
the scene.
The ComGS evaluation similarly uses the recovered
lighting and the object's supplied material attributes.
The runtime adapter updates surface shading and shadows
during object motion.
These comparisons therefore evaluate known-material
insertion adapters rather than the original methods'
scene-rendering pipelines alone.

\paragraph{Hardware and runtime settings.}
HDR estimation and lighting-field optimization are
performed offline on an NVIDIA A800.
The estimated lighting assets are then reused for rendering.
Static and moving FPS are measured on an NVIDIA RTX 3090
at $1920\times1080$, using consistent runtime settings
across the five custom configurations.
After warm-up, we report the median of three
GPU-synchronized timing windows, excluding loading
and offline preprocessing.
Moving FPS includes per-frame lighting and shadow
updates during continuous object motion.
For GaSLight and GS-IR, runtime measurements include
shadows, while quality scores retain their archived
offline rendering configurations.

\subsection{Evaluation Protocol}
\label{sec:supp_evaluation}

\paragraph{Image correspondence.}
Each prediction is paired with the ground-truth image
from the same camera view and object configuration.
Within each benchmark, all methods share the evaluation
views, object geometry, placement, and material attributes.
We evaluate all six views of each custom configuration
and all 72 views of each ComGS scene--object combination.
The views selected for qualitative figures do not alter
the quantitative evaluation set.

\paragraph{Quality metrics.}
We report PSNR, SSIM, and LPIPS for both full images
and object regions of interest.
Full-image evaluation measures agreement over the complete
rendered image, whereas ROI evaluation focuses on the
inserted object's appearance.
For each evaluation view, the same object-region definition
and metric preprocessing are applied to every method.
The regions are determined from object geometry or
segmentation information rather than prediction errors.
Higher PSNR and SSIM indicate better reconstruction
quality, while lower LPIPS indicates greater perceptual
similarity.

\paragraph{Result aggregation.}
Metrics are first computed for individual views and
averaged within each scene--object configuration.
The custom benchmark score is the mean over its five
configurations, and the ComGS score is the mean over
its 16 combinations.
Overall quality is computed by equally averaging the
two dataset means:
\begin{equation}
    \overline{m}_{\mathrm{overall}}
    =\frac{1}{2}
    \left(
        \overline{m}_{\mathrm{custom}}
        +\overline{m}_{\mathrm{ComGS}}
    \right),
    \label{eq:supp_metric_aggregation}
\end{equation}
where $m$ denotes PSNR, SSIM, or LPIPS.
This gives the two benchmarks equal weight despite
their different numbers of evaluation images.
Aggregation uses unrounded values; rounding is applied
only when reporting the final results.

\paragraph{Static and moving performance.}
Static FPS measures rendering with the inserted object
held at a fixed position.
Moving FPS measures continuous object motion with
position-dependent lighting and shadow updates enabled.
Replaying pre-rendered frames or moving an object while
keeping its original lighting estimate fixed does not
qualify as moving relighting.
The symbol $\times$ indicates that this functionality
is unsupported by the evaluated pipeline, rather than
a claim that the underlying method cannot be extended.

Runtime evaluation covers all five custom configurations
and four representative ComGS scene--object combinations.
We compute the mean FPS within each dataset and then
equally average the two dataset means.
The playback frame rate of an offline comparison video
is independent of these measured rendering rates.

\paragraph{Ablation protocol.}
Each ablation disables the specified component while
retaining the remaining evaluation settings.
All variants use the same evaluation views and
ground-truth images as the full method.
The overall ablation scores follow the same equal-dataset
aggregation rule as the main quality comparison.

\section{Full Comparison Results}
\label{sec:supp_comparisons}

We report complete per-configuration results for all seven
methods on both benchmarks.
Each table includes PSNR, SSIM, and LPIPS over full images
and object regions of interest.
The best result for each metric within each configuration
is highlighted in bold, based on unrounded values.
Dataset averages follow the aggregation procedure in
Section~\ref{sec:supp_evaluation}.

We also provide visual comparisons covering all five
custom scenes and all 16 scene--object combinations
in ComGS.
For each custom scene, two representative views are shown
along with enlarged object regions using identical crops
across methods.
For ComGS, each figure presents all four evaluated objects
within one scene from matched viewpoints.
Columns consistently show Original Insert, DiffusionLight,
LiMo, GaSLight, GS-IR, ComGS, Ours, and ground truth.
These comparisons complement the examples in the main
paper, showing differences in object brightness, color,
material appearance, and shadows across the evaluated
scenes.

\begin{figure*}[t]
    \centering
    \includegraphics[width=\linewidth]{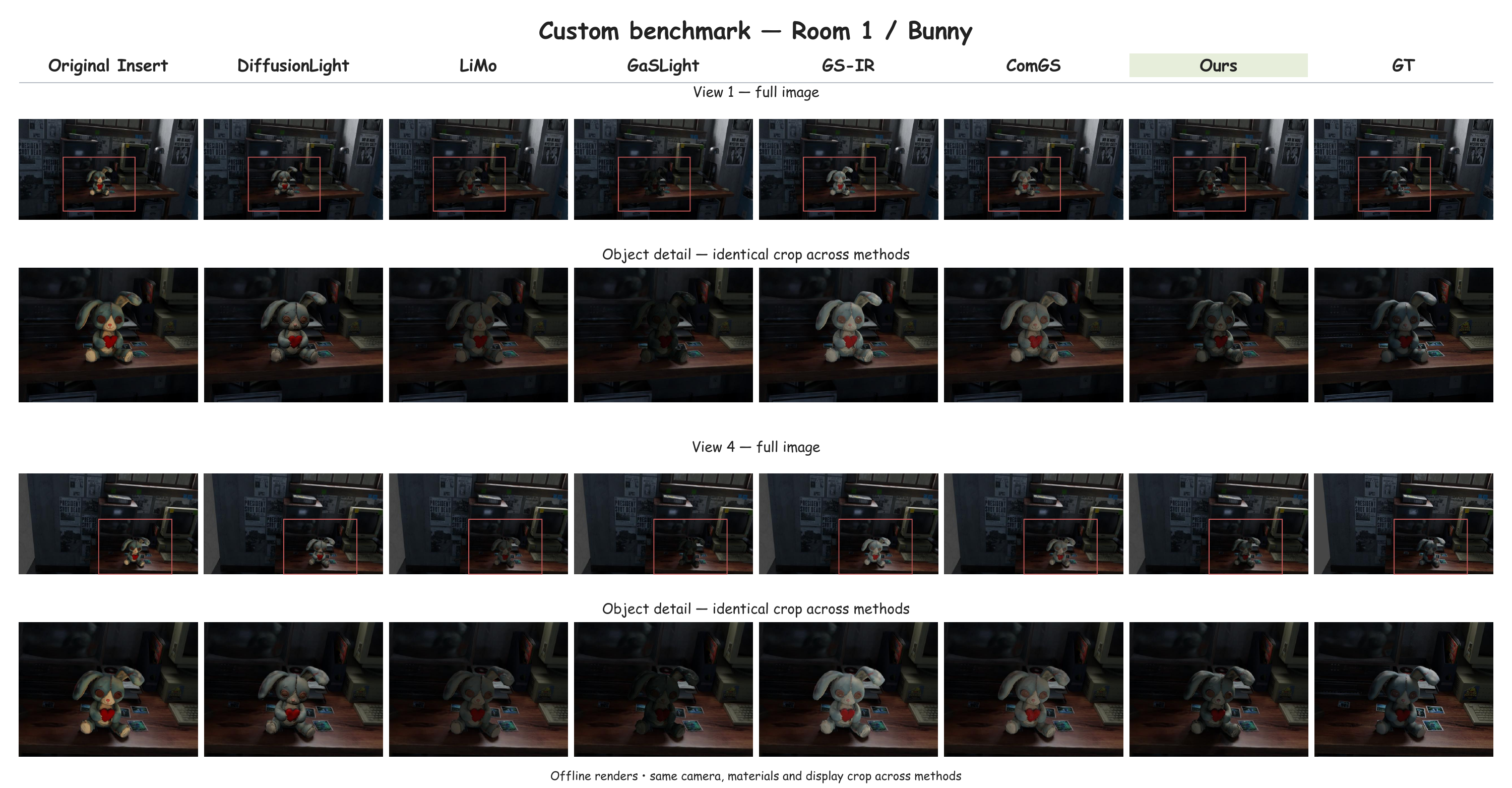}
    \caption{Qualitative comparison on the Room 1 / Bunny scene of our custom benchmark. Two views and corresponding object details are shown. Columns show Original Insert, DiffusionLight, LiMo, GaSLight, GS-IR, ComGS, Ours, and ground truth.}
    \label{fig:supp_custom_blender_room1_inserted}
\end{figure*}

\begin{figure*}[t]
    \centering
    \includegraphics[width=\linewidth]{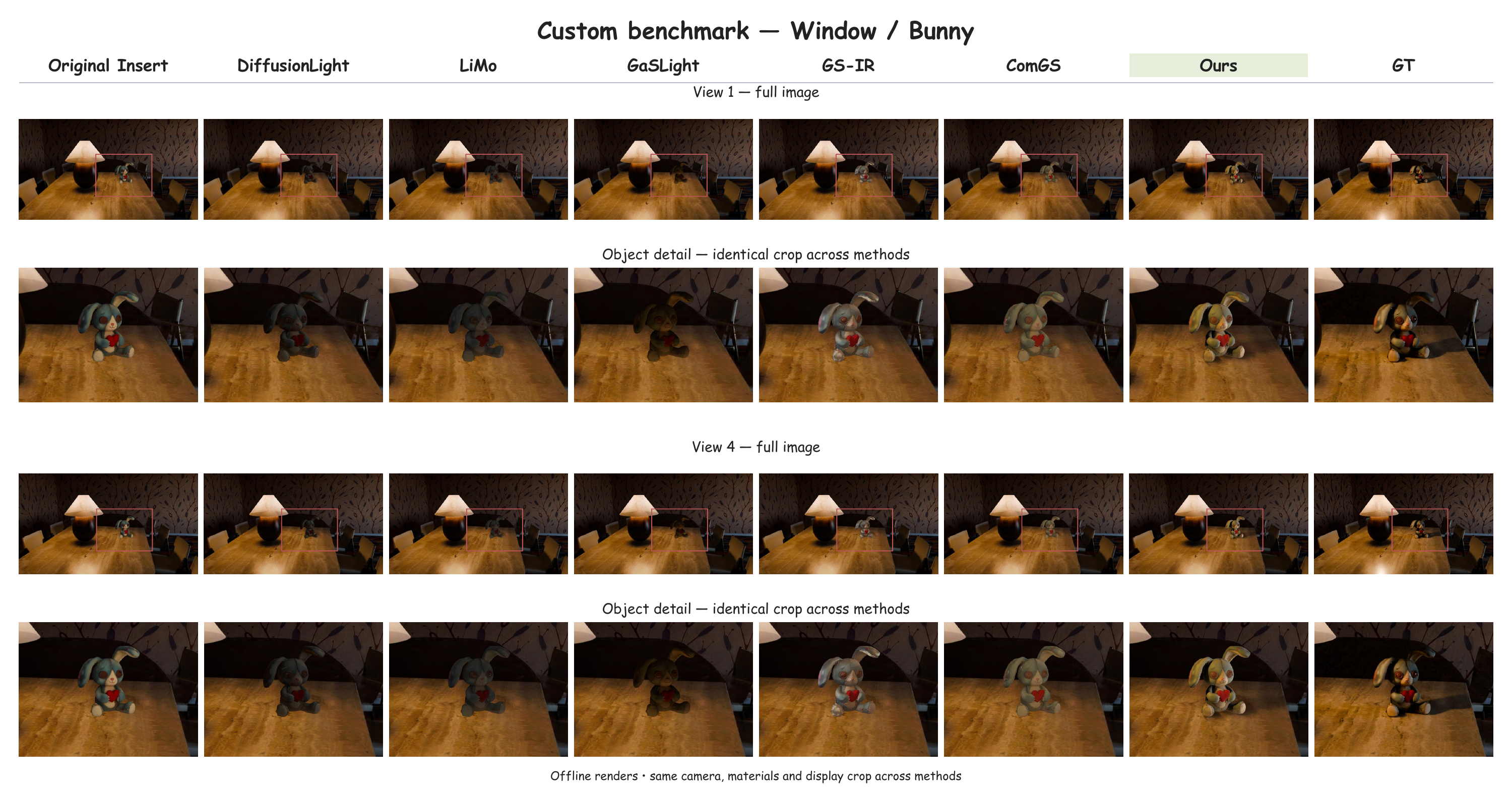}
    \caption{Qualitative comparison on the Window / Bunny scene of our custom benchmark. Two views and corresponding object details are shown. Columns show Original Insert, DiffusionLight, LiMo, GaSLight, GS-IR, ComGS, Ours, and ground truth.}
    \label{fig:supp_custom_window_banny}
\end{figure*}

\begin{figure*}[t]
    \centering
    \includegraphics[width=\linewidth]{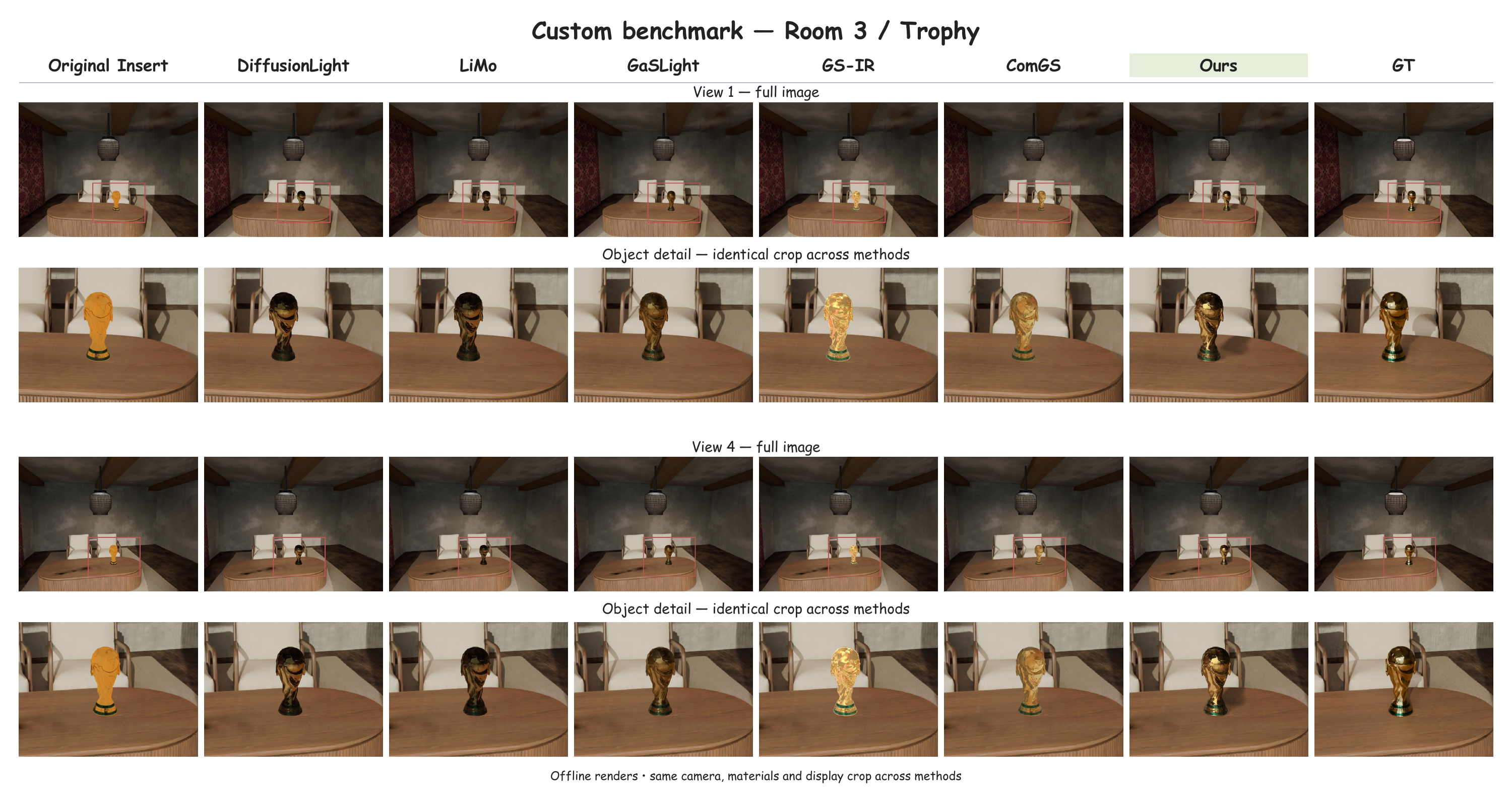}
    \caption{Qualitative comparison on the Room 3 / Trophy scene of our custom benchmark. Two views and corresponding object details are shown. Columns show Original Insert, DiffusionLight, LiMo, GaSLight, GS-IR, ComGS, Ours, and ground truth.}
    \label{fig:supp_custom_room3_no_object}
\end{figure*}

\begin{figure*}[t]
    \centering
    \includegraphics[width=\linewidth]{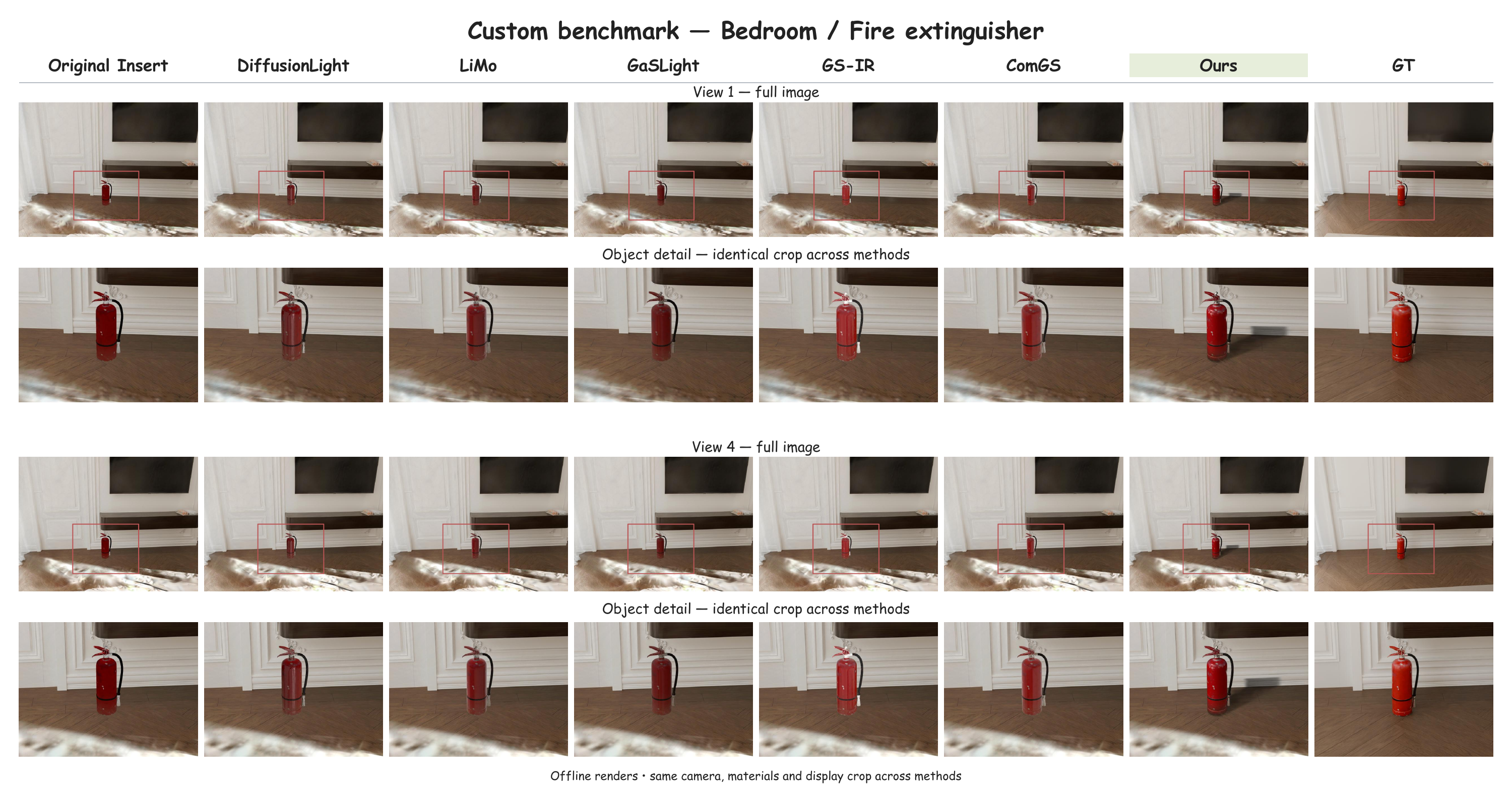}
    \caption{Qualitative comparison on the Bedroom / Fire extinguisher scene of our custom benchmark. Two views and corresponding object details are shown. Columns show Original Insert, DiffusionLight, LiMo, GaSLight, GS-IR, ComGS, Ours, and ground truth.}
    \label{fig:supp_custom_bedroom_red_fire}
\end{figure*}

\begin{figure*}[t]
    \centering
    \includegraphics[width=\linewidth]{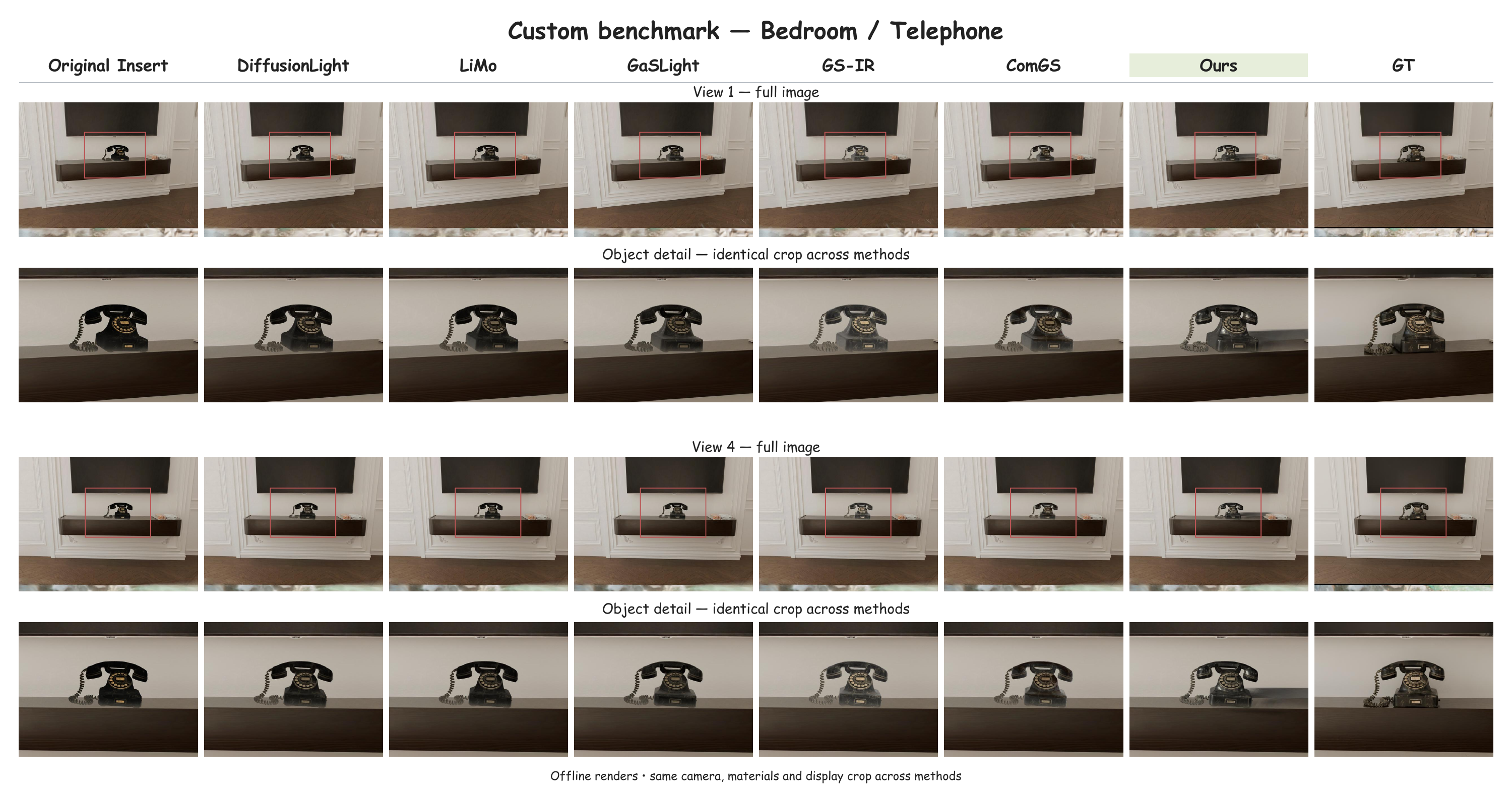}
    \caption{Qualitative comparison on the Bedroom / Telephone scene of our custom benchmark. Two views and corresponding object details are shown. Columns show Original Insert, DiffusionLight, LiMo, GaSLight, GS-IR, ComGS, Ours, and ground truth.}
    \label{fig:supp_custom_bedroom_telephone}
\end{figure*}

\begin{figure*}[t]
    \centering
    \includegraphics[width=\linewidth]{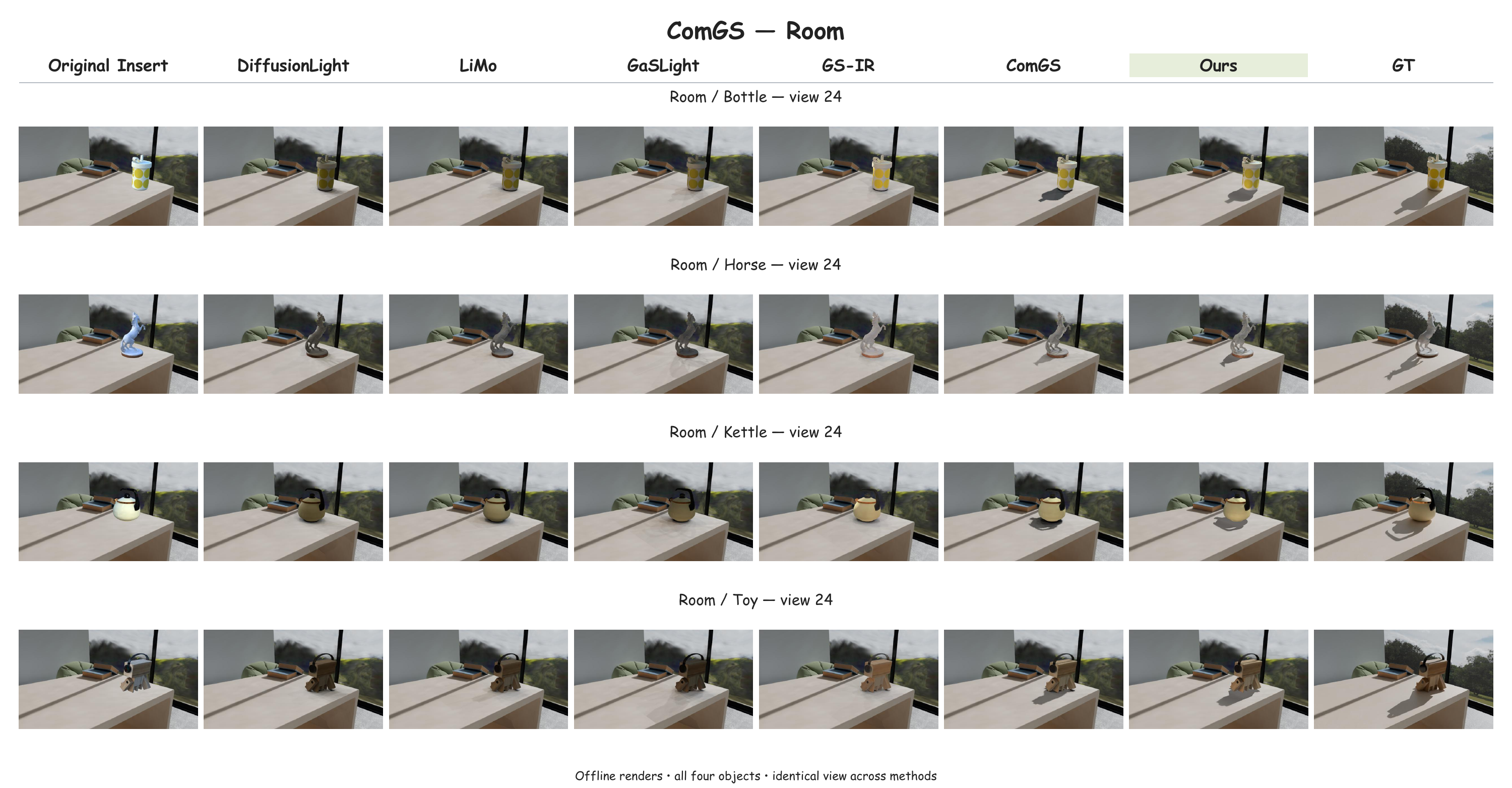}
    \caption{Qualitative comparison on the Room scene of ComGS, covering all four evaluated objects. Columns show Original Insert, DiffusionLight, LiMo, GaSLight, GS-IR, ComGS, Ours, and ground truth.}
    \label{fig:supp_comgs_room}
\end{figure*}

\begin{figure*}[t]
    \centering
    \includegraphics[width=\linewidth]{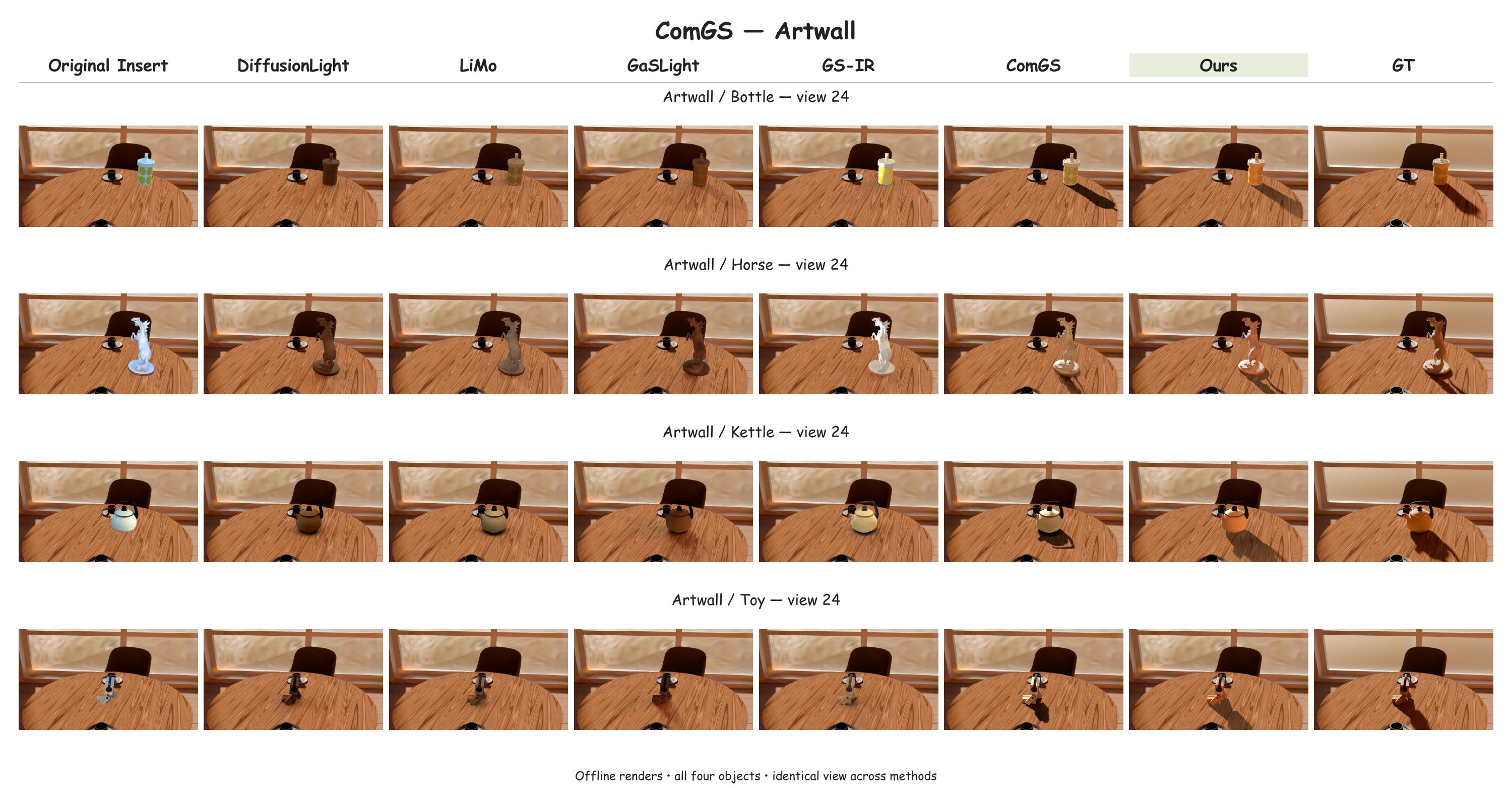}
    \caption{Qualitative comparison on the Artwall scene of ComGS, covering all four evaluated objects. Columns show Original Insert, DiffusionLight, LiMo, GaSLight, GS-IR, ComGS, Ours, and ground truth.}
    \label{fig:supp_comgs_artwall}
\end{figure*}

\begin{figure*}[t]
    \centering
    \includegraphics[width=\linewidth]{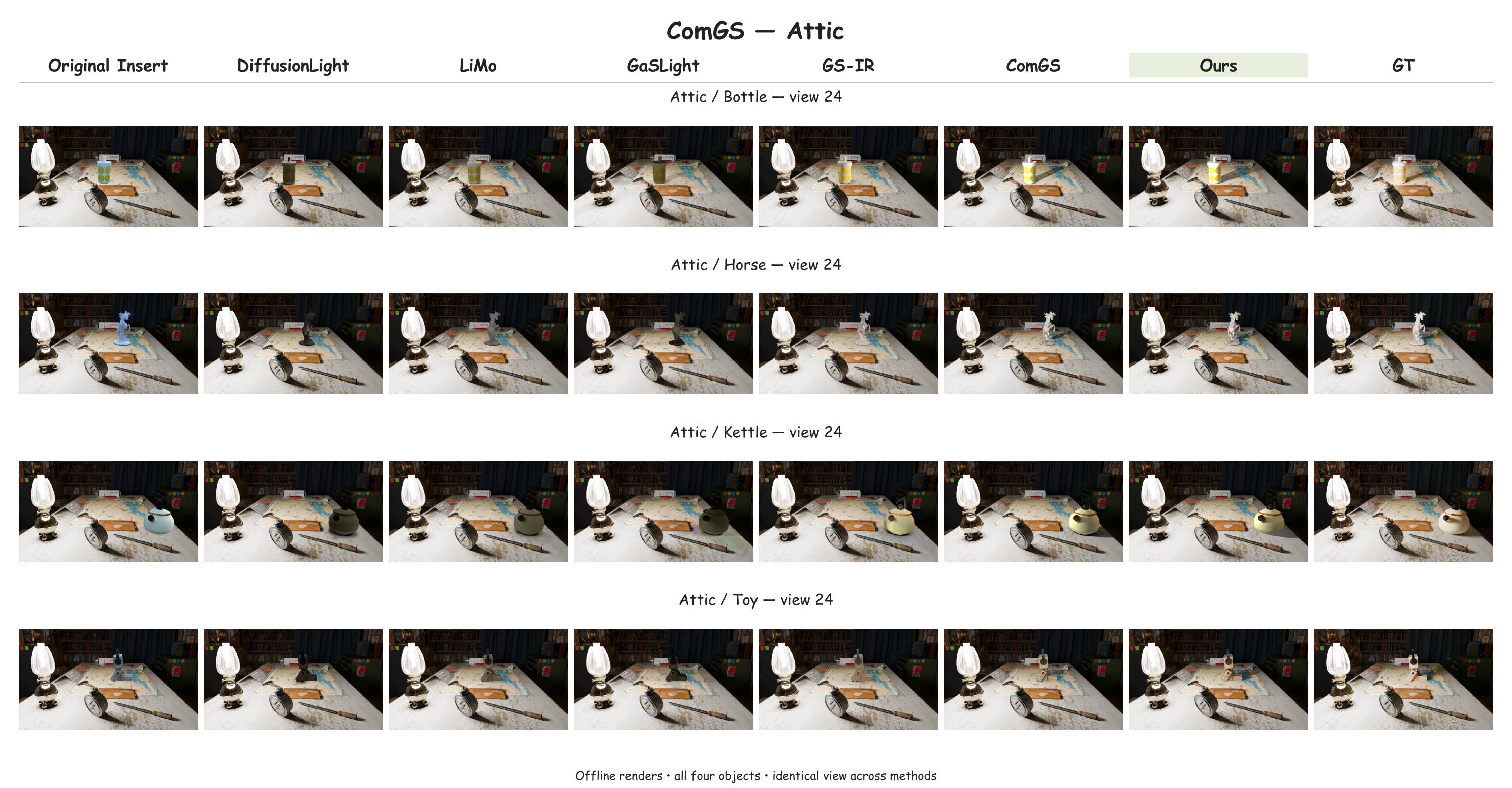}
    \caption{Qualitative comparison on the Attic scene of ComGS, covering all four evaluated objects. Columns show Original Insert, DiffusionLight, LiMo, GaSLight, GS-IR, ComGS, Ours, and ground truth.}
    \label{fig:supp_comgs_attic}
\end{figure*}

\begin{figure*}[t]
    \centering
    \includegraphics[width=\linewidth]{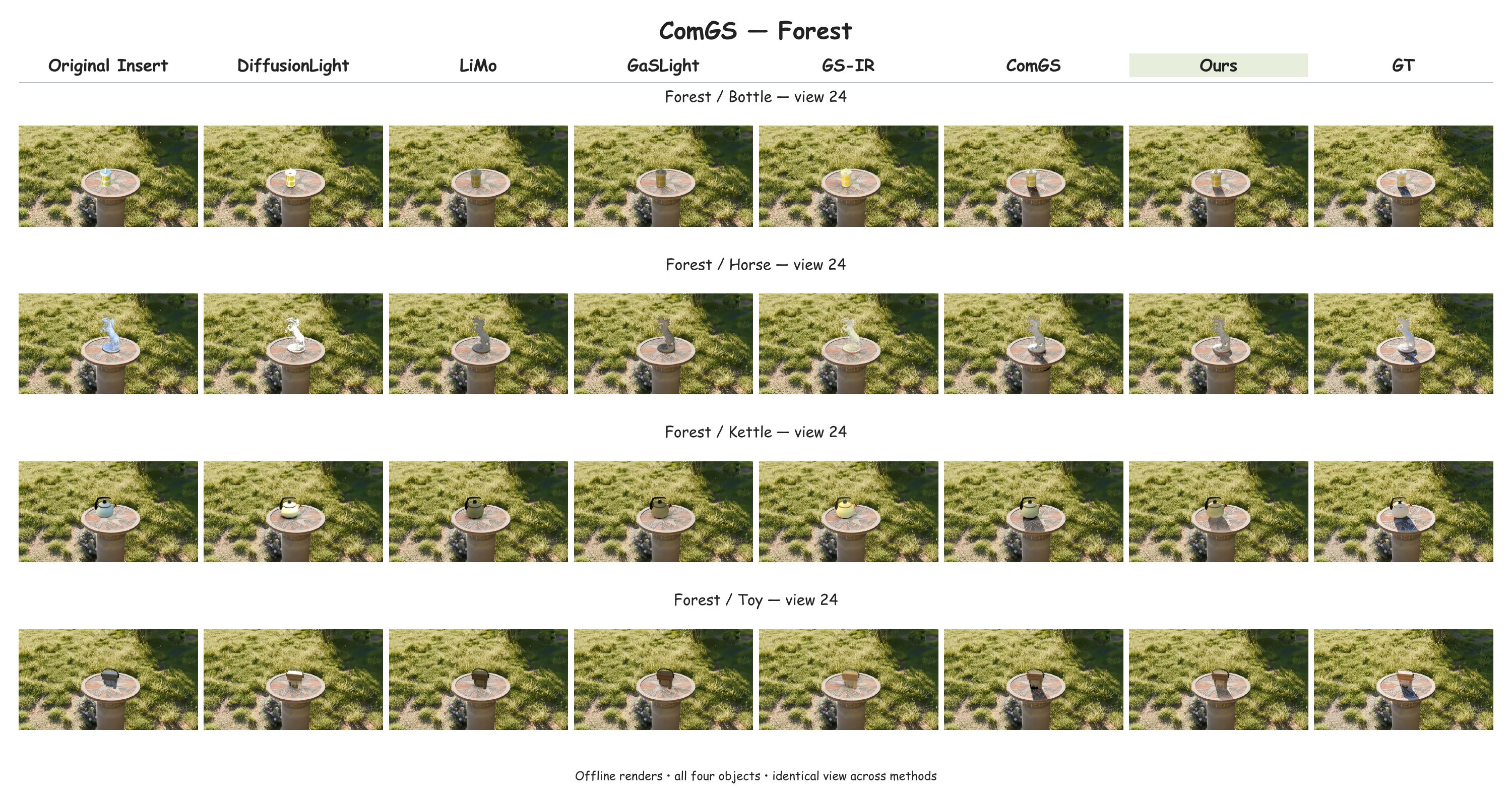}
    \caption{Qualitative comparison on the Forest scene of ComGS, covering all four evaluated objects. Columns show Original Insert, DiffusionLight, LiMo, GaSLight, GS-IR, ComGS, Ours, and ground truth.}
    \label{fig:supp_comgs_forest}
\end{figure*}

\subsection{Results on the Custom Benchmark}
\label{sec:supp_custom_results}

Tables~\ref{tab:supp_custom_detail_1}
and~\ref{tab:supp_custom_detail_2} report results for all
five custom configurations, with each row averaged over
six matched views.
The first table covers the two bunny configurations,
while the second covers the trophy, fire extinguisher,
and telephone.
The corresponding visual comparisons use matched views
and identical object crops across methods.

The results reveal differences that are obscured by
dataset averages.
Our method achieves the best ROI SSIM and LPIPS in both
bunny configurations and both bedroom configurations.
GaSLight performs best across all six metrics for the
trophy, while LiMo achieves the best full-image SSIM
and LPIPS for Room 1.
These variations indicate that the overall improvement
does not imply superior performance for every object
and metric.

\begin{table*}[t]
\centering
\caption{Results on the two custom bunny configurations,
averaged over six views. Best results within each
configuration are bold.}
\label{tab:supp_custom_detail_1}
\setlength{\tabcolsep}{4pt}
\renewcommand{\arraystretch}{1.05}
\small
\begin{tabular}{@{}llrrrrrr@{}}
\toprule
& & \multicolumn{3}{c}{Full image}
& \multicolumn{3}{c}{Object ROI} \\
\cmidrule(lr){3-5}\cmidrule(lr){6-8}
Configuration & Method
& PSNR$\uparrow$ & SSIM$\uparrow$ & LPIPS$\downarrow$
& PSNR$\uparrow$ & SSIM$\uparrow$ & LPIPS$\downarrow$ \\
\midrule
Room 1 / Bunny & Original Insert
& 28.43 & 0.8676 & 0.1930 & 15.38 & 0.7585 & 0.2157 \\
& DiffusionLight
& 29.30 & 0.8670 & 0.1922 & 17.91 & 0.7426 & 0.1992 \\
& LiMo
& 29.60 & \textbf{0.8719} & \textbf{0.1895}
& 19.16 & 0.8668 & 0.1350 \\
& GaSLight
& 28.79 & 0.8677 & 0.1926 & 16.34 & 0.7602 & 0.2096 \\
& GS-IR
& 27.96 & 0.8656 & 0.1937 & 14.30 & 0.7083 & 0.2270 \\
& ComGS
& 28.93 & 0.8675 & 0.1924 & 16.70 & 0.7547 & 0.1975 \\
& Ours
& \textbf{30.09} & 0.8705 & 0.1911
& \textbf{22.53} & \textbf{0.8695} & \textbf{0.1342} \\
\midrule
Window / Bunny & Original Insert
& 30.01 & 0.8761 & 0.1538 & 15.31 & 0.6739 & 0.2611 \\
& DiffusionLight
& 29.72 & 0.8757 & 0.1549 & 14.53 & 0.6582 & 0.3095 \\
& LiMo
& 30.00 & 0.8758 & 0.1551 & 15.26 & 0.6641 & 0.3259 \\
& GaSLight
& 29.53 & 0.8748 & 0.1559 & 14.07 & 0.6219 & 0.3460 \\
& GS-IR
& 29.67 & 0.8751 & 0.1555 & 14.47 & 0.6378 & 0.3146 \\
& ComGS
& 30.06 & 0.8756 & 0.1550
& \textbf{15.47} & 0.6559 & 0.2957 \\
& Ours
& \textbf{30.34} & \textbf{0.8769} & \textbf{0.1526}
& 15.41 & \textbf{0.6845} & \textbf{0.2478} \\
\bottomrule
\end{tabular}
\end{table*}

\begin{table*}[t]
\centering
\caption{Results on the remaining three custom configurations,
averaged over six views. Best results within each
configuration are bold.}
\label{tab:supp_custom_detail_2}
\setlength{\tabcolsep}{4pt}
\renewcommand{\arraystretch}{1.05}
\small
\begin{tabular}{@{}llrrrrrr@{}}
\toprule
& & \multicolumn{3}{c}{Full image}
& \multicolumn{3}{c}{Object ROI} \\
\cmidrule(lr){3-5}\cmidrule(lr){6-8}
Configuration & Method
& PSNR$\uparrow$ & SSIM$\uparrow$ & LPIPS$\downarrow$
& PSNR$\uparrow$ & SSIM$\uparrow$ & LPIPS$\downarrow$ \\
\midrule
Room 3 / Trophy & Original Insert
& 29.62 & 0.8957 & 0.2949 & 10.84 & 0.4798 & 0.3569 \\
& DiffusionLight
& 30.81 & 0.8965 & 0.2936 & 13.95 & 0.5516 & 0.2200 \\
& LiMo
& 30.70 & 0.8964 & 0.2937 & 13.57 & 0.5493 & 0.2304 \\
& GaSLight
& \textbf{31.31} & \textbf{0.8967} & \textbf{0.2933}
& \textbf{15.77} & \textbf{0.5764} & \textbf{0.2078} \\
& GS-IR
& 28.53 & 0.8949 & 0.2954 & 8.84 & 0.4001 & 0.3967 \\
& ComGS
& 30.12 & 0.8957 & 0.2944 & 11.96 & 0.4713 & 0.3139 \\
& Ours
& 31.23 & 0.8963 & 0.2936 & 15.70 & 0.5615 & 0.2241 \\
\midrule
Bedroom / Fire extinguisher & Original Insert
& 17.76 & 0.8728 & \textbf{0.1936}
& 14.69 & 0.5640 & 0.1771 \\
& DiffusionLight
& 17.75 & 0.8721 & 0.1952 & 14.53 & 0.4945 & 0.2956 \\
& LiMo
& 17.77 & 0.8725 & 0.1939 & 15.37 & 0.5344 & 0.1811 \\
& GaSLight
& \textbf{17.77} & \textbf{0.8731} & 0.1940
& 15.61 & 0.5850 & 0.1817 \\
& GS-IR
& 17.76 & 0.8726 & 0.1940 & 14.97 & 0.5346 & 0.2020 \\
& ComGS
& 17.77 & 0.8725 & 0.1937 & 15.56 & 0.5330 & 0.1747 \\
& Ours
& 17.77 & 0.8723 & 0.1946
& \textbf{17.22} & \textbf{0.6064} & \textbf{0.1435} \\
\midrule
Bedroom / Telephone & Original Insert
& 26.19 & 0.9281 & 0.1219 & 13.38 & 0.4441 & 0.2651 \\
& DiffusionLight
& 26.37 & 0.9287 & 0.1216 & 13.91 & 0.4724 & 0.2526 \\
& LiMo
& 26.38 & \textbf{0.9287} & 0.1215
& 13.94 & 0.4727 & 0.2456 \\
& GaSLight
& \textbf{26.41} & 0.9287 & \textbf{0.1212}
& 14.04 & 0.4697 & 0.2269 \\
& GS-IR
& 26.27 & 0.9284 & 0.1212 & 13.30 & 0.4481 & 0.2242 \\
& ComGS
& 26.38 & 0.9283 & 0.1217 & 13.75 & 0.4463 & 0.2417 \\
& Ours
& 26.03 & 0.9268 & 0.1242
& \textbf{14.42} & \textbf{0.4768} & \textbf{0.2169} \\
\bottomrule
\end{tabular}
\end{table*}

\subsection{Results on the ComGS Benchmark}
\label{sec:supp_comgs_results}

Tables~\ref{tab:supp_comgs_room},
\ref{tab:supp_comgs_artwall},
\ref{tab:supp_comgs_attic}, and~\ref{tab:supp_comgs_forest}
report all 16 ComGS scene--object combinations.
Each scene contains Bottle, Horse, Kettle, and Toy,
and each row averages 72 matched evaluation views.
This organization enables comparisons across objects
within a scene and across illumination conditions
for the same object.

Our method achieves the highest full-image PSNR in
all 16 combinations.
The ROI results are more varied: our method performs
particularly well on Artwall Horse, Kettle, and Toy,
where it achieves the best scores across all six metrics.
ComGS retains advantages in several ROI metrics in
Room, Attic, and Forest, while DiffusionLight achieves
the best ROI PSNR and LPIPS for Forest Toy.
The detailed results therefore complement the overall
averages by exposing configuration-dependent differences.

The accompanying offline video presents all evaluation
views in synchronized comparisons of the seven methods
and ground truth.
The inserted object remains fixed while the camera
changes, exposing view-dependent appearance differences.
These sequences are offline quality comparisons;
their playback rate is not a measurement of real-time
relighting performance.

\begin{table*}[t]
\centering
\caption{Per-object results in the ComGS Room scene,
averaged over 72 views. Best results within each
configuration are bold.}
\label{tab:supp_comgs_room}
\setlength{\tabcolsep}{4pt}
\renewcommand{\arraystretch}{1.05}
\small
\begin{tabular}{@{}llrrrrrr@{}}
\toprule
& & \multicolumn{3}{c}{Full image}
& \multicolumn{3}{c}{Object ROI} \\
\cmidrule(lr){3-5}\cmidrule(lr){6-8}
Object & Method
& PSNR$\uparrow$ & SSIM$\uparrow$ & LPIPS$\downarrow$
& PSNR$\uparrow$ & SSIM$\uparrow$ & LPIPS$\downarrow$ \\
\midrule
Bottle & Original Insert
& 22.67 & 0.8505 & 0.1800 & 11.91 & 0.5821 & 0.2268 \\
& DiffusionLight
& 22.32 & 0.8491 & 0.1812 & 12.89 & 0.6078 & 0.2171 \\
& LiMo
& 22.53 & 0.8510 & 0.1826 & 12.55 & 0.6463 & 0.2074 \\
& GaSLight
& 22.04 & 0.8494 & 0.1854 & 10.90 & 0.6137 & 0.2350 \\
& GS-IR
& 23.41 & 0.8494 & 0.1866 & 14.91 & 0.6087 & 0.2099 \\
& ComGS
& 24.25 & 0.8513 & 0.1776
& 16.77 & \textbf{0.6634} & \textbf{0.1629} \\
& Ours
& \textbf{24.69} & \textbf{0.8525} & \textbf{0.1758}
& \textbf{16.83} & 0.6607 & 0.1760 \\
\midrule
Horse & Original Insert
& 23.11 & 0.8405 & 0.1891 & 11.90 & 0.6077 & 0.2947 \\
& DiffusionLight
& 22.52 & 0.8396 & 0.1918 & 11.77 & 0.6330 & 0.2595 \\
& LiMo
& 22.72 & 0.8422 & 0.1910 & 11.98 & 0.6653 & 0.2616 \\
& GaSLight
& 21.96 & 0.8399 & 0.1937 & 10.21 & 0.6496 & 0.2785 \\
& GS-IR
& 23.89 & 0.8418 & 0.1919 & 14.44 & 0.6570 & 0.2448 \\
& ComGS
& 24.97 & \textbf{0.8453} & 0.1806
& 17.59 & \textbf{0.7060} & \textbf{0.1957} \\
& Ours
& \textbf{24.99} & 0.8447 & \textbf{0.1790}
& \textbf{17.88} & 0.6984 & 0.1986 \\
\midrule
Kettle & Original Insert
& 21.51 & 0.8430 & 0.1951 & 11.53 & 0.6840 & 0.2675 \\
& DiffusionLight
& 21.26 & 0.8423 & 0.1966 & 12.43 & 0.7156 & 0.2294 \\
& LiMo
& 21.59 & 0.8432 & 0.1946 & 12.72 & 0.7209 & 0.2206 \\
& GaSLight
& 21.52 & 0.8433 & 0.1964 & 11.31 & 0.7154 & 0.2301 \\
& GS-IR
& 22.44 & 0.8427 & 0.1985 & 13.82 & 0.7067 & 0.2216 \\
& ComGS
& 23.41 & 0.8448 & 0.1911
& 16.22 & \textbf{0.7581} & 0.1879 \\
& Ours
& \textbf{23.70} & \textbf{0.8456} & \textbf{0.1907}
& \textbf{16.42} & 0.7514 & \textbf{0.1873} \\
\midrule
Toy & Original Insert
& 22.41 & 0.8388 & 0.1927 & 14.97 & 0.6342 & 0.2755 \\
& DiffusionLight
& 22.22 & 0.8396 & 0.1913 & 14.51 & 0.6721 & 0.2193 \\
& LiMo
& 22.10 & 0.8407 & 0.1915 & 13.50 & 0.6800 & 0.2275 \\
& GaSLight
& 22.02 & 0.8395 & 0.1915 & 12.00 & 0.6484 & 0.2501 \\
& GS-IR
& 23.09 & 0.8408 & 0.1927 & 16.22 & 0.6759 & 0.2274 \\
& ComGS
& 23.97 & 0.8429 & 0.1842
& 17.55 & \textbf{0.7019} & \textbf{0.1883} \\
& Ours
& \textbf{24.24} & \textbf{0.8431} & \textbf{0.1825}
& \textbf{17.72} & 0.6966 & 0.1894 \\
\bottomrule
\end{tabular}
\end{table*}

\begin{table*}[t]
\centering
\caption{Per-object results in the ComGS Artwall scene,
averaged over 72 views. Best results within each
configuration are bold.}
\label{tab:supp_comgs_artwall}
\setlength{\tabcolsep}{4pt}
\renewcommand{\arraystretch}{1.05}
\small
\begin{tabular}{@{}llrrrrrr@{}}
\toprule
& & \multicolumn{3}{c}{Full image}
& \multicolumn{3}{c}{Object ROI} \\
\cmidrule(lr){3-5}\cmidrule(lr){6-8}
Object & Method
& PSNR$\uparrow$ & SSIM$\uparrow$ & LPIPS$\downarrow$
& PSNR$\uparrow$ & SSIM$\uparrow$ & LPIPS$\downarrow$ \\
\midrule
Bottle & Original Insert
& 22.58 & 0.9214 & 0.1110 & 10.88 & 0.6270 & 0.3994 \\
& DiffusionLight
& 21.48 & 0.9172 & 0.1087 & 8.65 & 0.5469 & 0.3343 \\
& LiMo
& 22.53 & 0.9197 & 0.1074 & 11.68 & 0.5979 & 0.3077 \\
& GaSLight
& 21.78 & 0.9176 & 0.1072 & 8.67 & 0.5516 & 0.3020 \\
& GS-IR
& 22.62 & 0.9184 & 0.1080 & 11.10 & 0.5516 & 0.3348 \\
& ComGS
& 24.25 & 0.9213 & 0.1097
& \textbf{15.55} & \textbf{0.7011} & \textbf{0.2508} \\
& Ours
& \textbf{25.01} & \textbf{0.9235} & \textbf{0.1054}
& 14.82 & 0.6972 & 0.2527 \\
\midrule
Horse & Original Insert
& 20.94 & 0.9067 & 0.1247 & 8.90 & 0.5955 & 0.3854 \\
& DiffusionLight
& 21.19 & 0.9113 & 0.1159 & 9.19 & 0.6549 & 0.3135 \\
& LiMo
& 21.70 & 0.9098 & 0.1163 & 10.03 & 0.6326 & 0.3237 \\
& GaSLight
& 20.10 & 0.9069 & 0.1166 & 7.78 & 0.6131 & 0.3183 \\
& GS-IR
& 21.79 & 0.9078 & 0.1173 & 9.97 & 0.6111 & 0.3150 \\
& ComGS
& 25.15 & 0.9145 & 0.1090 & 14.91 & 0.7260 & 0.2166 \\
& Ours
& \textbf{26.45} & \textbf{0.9190} & \textbf{0.1043}
& \textbf{16.44} & \textbf{0.7555} & \textbf{0.1945} \\
\midrule
Kettle & Original Insert
& 20.79 & 0.9094 & 0.1171 & 9.46 & 0.6411 & 0.3255 \\
& DiffusionLight
& 21.29 & 0.9111 & 0.1136 & 10.64 & 0.6876 & 0.2613 \\
& LiMo
& 21.28 & 0.9090 & 0.1148 & 11.26 & 0.6529 & 0.2717 \\
& GaSLight
& 21.44 & 0.9104 & 0.1120 & 9.10 & 0.6425 & 0.2584 \\
& GS-IR
& 21.74 & 0.9084 & 0.1147 & 11.30 & 0.6429 & 0.2728 \\
& ComGS
& 23.47 & 0.9151 & 0.1130 & 13.55 & 0.7298 & 0.1951 \\
& Ours
& \textbf{26.30} & \textbf{0.9180} & \textbf{0.1050}
& \textbf{16.42} & \textbf{0.7651} & \textbf{0.1527} \\
\midrule
Toy & Original Insert
& 23.39 & 0.9234 & 0.1068 & 12.30 & 0.6178 & 0.3433 \\
& DiffusionLight
& 22.97 & 0.9233 & 0.1037 & 10.42 & 0.6261 & 0.2566 \\
& LiMo
& 23.08 & 0.9228 & 0.1037 & 11.19 & 0.6028 & 0.2619 \\
& GaSLight
& 22.74 & 0.9218 & 0.1035 & 8.81 & 0.5544 & 0.3026 \\
& GS-IR
& 24.00 & 0.9239 & 0.1042 & 13.06 & 0.6264 & 0.2727 \\
& ComGS
& 25.92 & 0.9303 & 0.1010 & 15.50 & 0.7110 & 0.2110 \\
& Ours
& \textbf{28.56} & \textbf{0.9305} & \textbf{0.0959}
& \textbf{18.36} & \textbf{0.7380} & \textbf{0.1776} \\
\bottomrule
\end{tabular}
\end{table*}

\begin{table*}[t]
\centering
\caption{Per-object results in the ComGS Attic scene,
averaged over 72 views. Best results within each
configuration are bold.}
\label{tab:supp_comgs_attic}
\setlength{\tabcolsep}{4pt}
\renewcommand{\arraystretch}{1.05}
\small
\begin{tabular}{@{}llrrrrrr@{}}
\toprule
& & \multicolumn{3}{c}{Full image}
& \multicolumn{3}{c}{Object ROI} \\
\cmidrule(lr){3-5}\cmidrule(lr){6-8}
Object & Method
& PSNR$\uparrow$ & SSIM$\uparrow$ & LPIPS$\downarrow$
& PSNR$\uparrow$ & SSIM$\uparrow$ & LPIPS$\downarrow$ \\
\midrule
Bottle & Original Insert
& 22.66 & 0.8707 & 0.1592 & 10.83 & 0.5639 & 0.2755 \\
& DiffusionLight
& 21.41 & 0.8671 & 0.1605 & 9.55 & 0.5086 & 0.2954 \\
& LiMo
& 22.87 & 0.8720 & \textbf{0.1571}
& 12.67 & 0.6501 & 0.2161 \\
& GaSLight
& 21.50 & 0.8668 & 0.1605 & 7.39 & 0.5060 & 0.3237 \\
& GS-IR
& 22.91 & 0.8700 & 0.1585 & 11.56 & 0.5662 & 0.2567 \\
& ComGS
& 25.06 & 0.8705 & 0.1604
& \textbf{16.78} & \textbf{0.7299} & \textbf{0.2127} \\
& Ours
& \textbf{25.97} & \textbf{0.8738} & 0.1603
& 16.11 & 0.7162 & 0.2265 \\
\midrule
Horse & Original Insert
& 22.79 & 0.8576 & 0.1700 & 10.05 & 0.6118 & 0.2969 \\
& DiffusionLight
& 20.90 & 0.8555 & 0.1709 & 7.59 & 0.5836 & 0.3159 \\
& LiMo
& 22.96 & 0.8615 & 0.1663 & 10.87 & 0.6838 & 0.2599 \\
& GaSLight
& 20.45 & 0.8525 & 0.1744 & 6.87 & 0.5827 & 0.3286 \\
& GS-IR
& 24.11 & 0.8615 & 0.1647 & 12.73 & 0.6892 & 0.2196 \\
& ComGS
& 26.13 & 0.8664 & \textbf{0.1630}
& 16.78 & \textbf{0.7876} & \textbf{0.1743} \\
& Ours
& \textbf{26.50} & \textbf{0.8678} & 0.1635
& \textbf{16.82} & 0.7870 & 0.1774 \\
\midrule
Kettle & Original Insert
& 23.82 & 0.8724 & 0.1580 & 11.13 & 0.6644 & 0.2772 \\
& DiffusionLight
& 21.82 & 0.8694 & 0.1569 & 7.93 & 0.6012 & 0.2802 \\
& LiMo
& 23.22 & 0.8742 & 0.1550 & 10.01 & 0.7014 & 0.2494 \\
& GaSLight
& 21.72 & 0.8670 & 0.1591 & 7.77 & 0.5923 & 0.3018 \\
& GS-IR
& 24.38 & 0.8725 & 0.1554 & 12.46 & 0.6743 & 0.2308 \\
& ComGS
& 26.82 & 0.8787 & \textbf{0.1522}
& \textbf{18.55} & \textbf{0.8004} & \textbf{0.1656} \\
& Ours
& \textbf{27.11} & \textbf{0.8795} & 0.1523
& 17.77 & 0.7986 & 0.1666 \\
\midrule
Toy & Original Insert
& 21.65 & 0.8568 & 0.1687 & 10.86 & 0.6388 & 0.3067 \\
& DiffusionLight
& 20.45 & 0.8542 & 0.1686 & 9.82 & 0.6229 & 0.2900 \\
& LiMo
& 22.45 & 0.8642 & 0.1614 & 13.03 & 0.7443 & 0.2114 \\
& GaSLight
& 20.48 & 0.8485 & 0.1715 & 9.21 & 0.5747 & 0.3097 \\
& GS-IR
& 22.24 & 0.8595 & 0.1632 & 12.25 & 0.6949 & 0.2261 \\
& ComGS
& 24.68 & 0.8696 & \textbf{0.1587}
& \textbf{16.75} & 0.8004 & 0.1784 \\
& Ours
& \textbf{25.60} & \textbf{0.8725} & 0.1602
& 16.47 & \textbf{0.8028} & \textbf{0.1774} \\
\bottomrule
\end{tabular}
\end{table*}

\begin{table*}[t]
\centering
\caption{Per-object results in the ComGS Forest scene,
averaged over 72 views. Best results within each
configuration are bold.}
\label{tab:supp_comgs_forest}
\setlength{\tabcolsep}{4pt}
\renewcommand{\arraystretch}{1.05}
\small
\begin{tabular}{@{}llrrrrrr@{}}
\toprule
& & \multicolumn{3}{c}{Full image}
& \multicolumn{3}{c}{Object ROI} \\
\cmidrule(lr){3-5}\cmidrule(lr){6-8}
Object & Method
& PSNR$\uparrow$ & SSIM$\uparrow$ & LPIPS$\downarrow$
& PSNR$\uparrow$ & SSIM$\uparrow$ & LPIPS$\downarrow$ \\
\midrule
Bottle & Original Insert
& 23.32 & 0.8261 & 0.1559 & 11.74 & 0.5041 & 0.2640 \\
& DiffusionLight
& 23.84 & 0.8268 & 0.1563 & 14.12 & 0.5989 & 0.2926 \\
& LiMo
& 22.73 & 0.8255 & 0.1562 & 8.10 & 0.4978 & 0.2897 \\
& GaSLight
& 22.65 & 0.8252 & 0.1565 & 7.33 & 0.4609 & 0.3062 \\
& GS-IR
& 23.69 & 0.8266 & 0.1561 & 14.53 & 0.6046 & 0.2503 \\
& ComGS
& 24.38 & 0.8278 & 0.1552
& \textbf{16.17} & \textbf{0.6708} & \textbf{0.2403} \\
& Ours
& \textbf{24.42} & \textbf{0.8283} & \textbf{0.1549}
& 15.30 & 0.6637 & 0.2598 \\
\midrule
Horse & Original Insert
& 22.33 & 0.8169 & 0.1596 & 11.07 & 0.5723 & 0.2717 \\
& DiffusionLight
& 23.30 & 0.8196 & 0.1609 & 14.26 & 0.7044 & 0.2166 \\
& LiMo
& 21.28 & 0.8156 & 0.1635 & 8.07 & 0.6023 & 0.3010 \\
& GaSLight
& 20.38 & 0.8131 & 0.1647 & 6.31 & 0.5393 & 0.3254 \\
& GS-IR
& 23.41 & 0.8194 & 0.1606 & 15.23 & 0.7031 & 0.2168 \\
& ComGS
& 23.89 & 0.8193 & 0.1620
& \textbf{17.82} & \textbf{0.7662} & \textbf{0.1799} \\
& Ours
& \textbf{24.05} & \textbf{0.8234} & \textbf{0.1555}
& 15.61 & 0.7377 & 0.2089 \\
\midrule
Kettle & Original Insert
& 22.23 & 0.8211 & 0.1596 & 12.99 & 0.7035 & 0.1788 \\
& DiffusionLight
& 22.40 & 0.8206 & 0.1607 & 13.40 & 0.6992 & 0.1967 \\
& LiMo
& 21.50 & 0.8195 & 0.1611 & 8.69 & 0.6414 & 0.2400 \\
& GaSLight
& 21.07 & 0.8184 & 0.1619 & 7.92 & 0.6164 & 0.2616 \\
& GS-IR
& 22.31 & 0.8211 & 0.1614 & 13.86 & 0.7361 & 0.2213 \\
& ComGS
& 23.84 & 0.8228 & 0.1578
& \textbf{15.70} & \textbf{0.7711} & \textbf{0.1552} \\
& Ours
& \textbf{23.84} & \textbf{0.8236} & \textbf{0.1574}
& 15.20 & 0.7672 & 0.1663 \\
\midrule
Toy & Original Insert
& 22.53 & 0.8234 & 0.1570 & 10.56 & 0.6010 & 0.2929 \\
& DiffusionLight
& 23.45 & 0.8248 & 0.1561
& \textbf{14.38} & 0.6806 & \textbf{0.2303} \\
& LiMo
& 21.78 & 0.8220 & 0.1577 & 7.28 & 0.5384 & 0.3152 \\
& GaSLight
& 21.55 & 0.8209 & 0.1584 & 6.70 & 0.5149 & 0.3269 \\
& GS-IR
& 22.83 & 0.8238 & 0.1574 & 12.08 & 0.6542 & 0.2742 \\
& ComGS
& 23.74 & 0.8247 & 0.1560
& 13.28 & \textbf{0.6977} & 0.2399 \\
& Ours
& \textbf{23.98} & \textbf{0.8260} & \textbf{0.1547}
& 13.41 & 0.6972 & 0.2341 \\
\bottomrule
\end{tabular}
\end{table*}

\section{Multi-Source Shadow Analysis}
\label{sec:supp_shadow_analysis}

\paragraph{Source-wise shadow visibility.}
Our spatial lighting representation supports illumination
from multiple sources, each of which can produce a
different shadow projection.
By evaluating occlusion separately for each source,
visibility can be applied to its corresponding lighting
contributions.
The representative-source configuration described in
the main paper can therefore be extended to multiple
dominant sources using an independent depth cubemap
for each selected source.
This extension allows different shadow directions
to coexist and update during object motion.

\paragraph{Controlled lighting setup.}
Secondary shadows are relatively weak in the original
scenes because one source often dominates the illumination.
To make multiple shadow directions easier to observe,
we introduce an additional neutral point light into
the bunny and telephone scenes.
The added light is positioned at a different azimuth
from the dominant original source and contributes
to mesh shading.
Its intensity is calibrated to provide 80\% of the
unmodified mean diffuse irradiance at the object contact
point under our receiver model.
For the telephone scene, we additionally double the
original semantic-source intensities while keeping
the added light fixed to balance the visibility
of the two shadow directions.
These lighting modifications are used only for this
controlled visualization and are excluded from
the main quantitative comparisons.

\begin{figure*}[t]
    \centering
    \includegraphics[width=\linewidth]{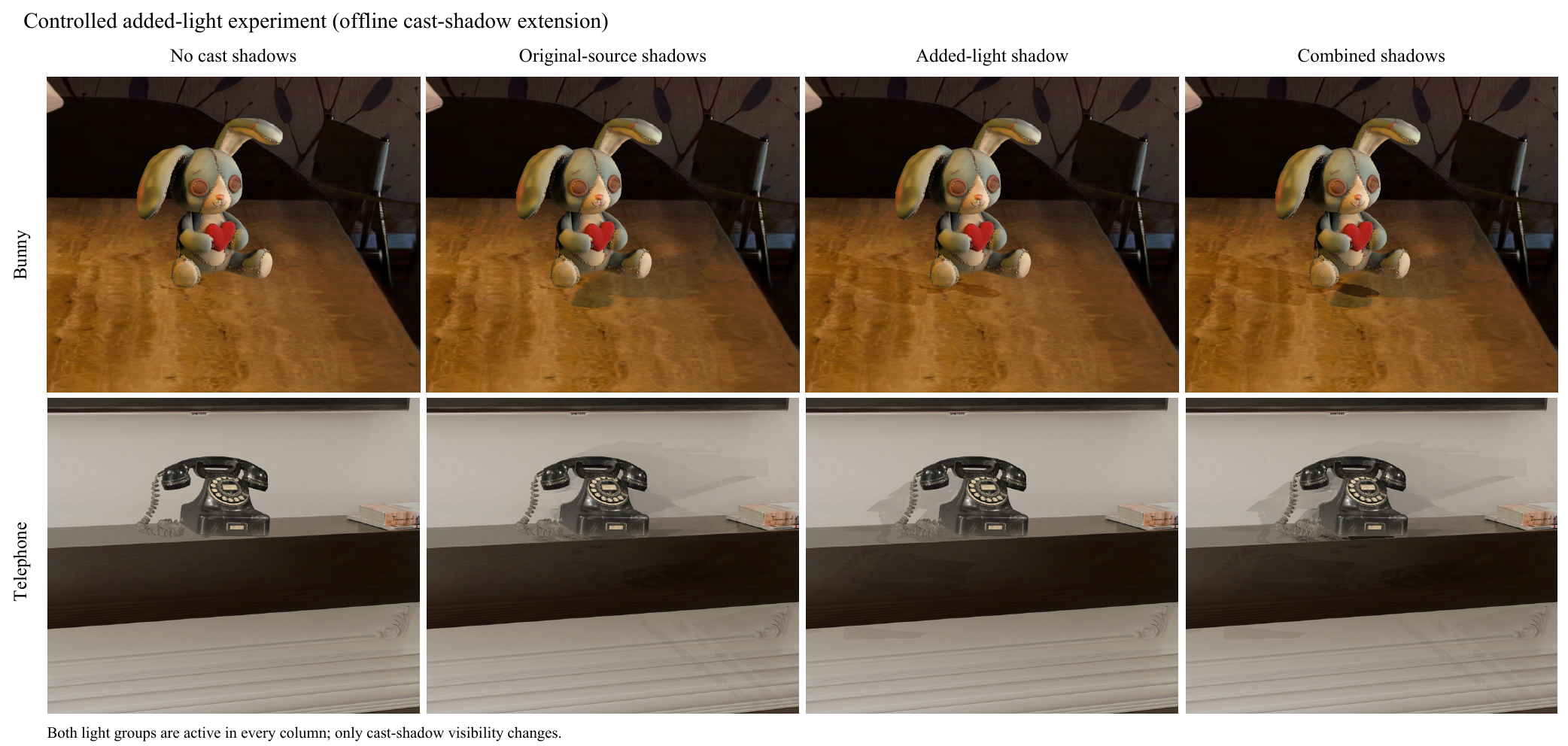}
    \caption{Controlled multi-source cast-shadow
    visualization in the bunny and telephone scenes.
    Columns show no cast shadows, shadows from the
    original sources, the added-light shadow,
    and their combination.
    All light groups remain active across columns.
    The telephone scene uses twofold original
    semantic-source intensities.
    Results use offline source-wise visibility
    with an approximate Gaussian shadow catcher.}
    \label{fig:supp_added_light_shadows}
\end{figure*}

\paragraph{Visualization protocol.}
Figure~\ref{fig:supp_added_light_shadows} separates the
original-source shadows, the added-light shadow,
and their combination.
All light groups remain active across columns;
only cast-shadow visibility changes.
For these visualizations, visibility is computed offline
by tracing rays from receivers reconstructed from
Gaussian depth to the original semantic VPLs and
the added light, using the inserted mesh as the occluder.
The Gaussian background retains its original radiance,
attenuated according to the fraction of visible
diffuse illumination.
This approximate shadow catcher does not reconstruct
the full background response to the modified lighting.
Mesh self-shadowing retains the native single-source
configuration in the displayed results.

\paragraph{Visual analysis.}
For the bunny, the added source produces a second
projection near the feet, partially overlapping
the original shadow.
For the telephone, the original and added sources
produce projections extending in different directions
across the wall and supporting surface.
Their combination demonstrates multiple cast shadows
within the same scene, with overlapping regions
receiving less illumination from the selected sources.
These examples illustrate how source-wise visibility
extends our lighting representation beyond a single
dominant shadow direction.

\section{Video Demonstrations}
\label{sec:supp_videos}

The supplementary videos complement the image-based
comparisons with results across all evaluated scenes,
a manually controlled $360^\circ$ camera orbit,
and an interactive object-manipulation demonstration.

\paragraph{Comparison videos.}
We provide comparison videos covering all evaluated
scenes from both benchmarks.
Within each comparison, the methods use matched
viewpoints and object configurations.
These sequences allow inspection of object brightness,
color response, highlights, and shadows across views,
complementing the representative images presented
in the paper and supplementary material.

\paragraph{Camera-orbit demonstration.}
A manually controlled $360^\circ$ camera orbit shows
the inserted object from different viewing directions.
The object remains fixed while the camera moves,
revealing changes in its visible surfaces and
view-dependent material appearance.
This demonstration illustrates the integration of
the mesh with the Gaussian scene beyond a single viewpoint.

\paragraph{Interactive object manipulation.}
The interaction video shows manual object movement
within the reconstructed scene.
As the object changes position, the renderer queries
the shared spatial lighting field and updates
its shading and shadows accordingly, without
repeating HDR estimation.
This demonstration highlights the reuse of scene-level
illumination for object placement and movement,
rather than relying on a fixed lighting estimate
at the initial insertion location.

\section{Limitations and Failure Cases}
\label{sec:supp_limitations}